\documentclass[twoside,11pt]{article}

\usepackage[T1]{fontenc}
\usepackage{lmodern}
\usepackage{amsmath,amssymb,mathtools}
\usepackage[preprint,nohyperref]{jmlr2e}
\usepackage{booktabs,microtype,graphicx,float,placeins,enumitem,xurl}
\usepackage[most]{tcolorbox}
\usepackage[colorlinks=true,citecolor=blue!60!black,linkcolor=blue!60!black,urlcolor=blue!60!black]{hyperref}
\hypersetup{
  pdftitle={Learning a Hidden Index Beyond Input-Aware Feature Spans},
  pdfauthor={Rui Wang}
}

\renewenvironment{proof}[1][Proof]{\par\noindent{\bfseries #1.\enspace}}{\hfill\BlackBox\\[2mm]}

\newtcolorbox[use counter=alg]{algbox}[2][]{enhanced,float=htb,
  colback=black!1.5,colframe=black!45,
  boxrule=0.6pt,arc=2pt,left=8pt,right=8pt,top=6pt,bottom=6pt,
  fonttitle=\bfseries\small,coltitle=black,colbacktitle=black!6,
  title={Algorithm~\thetcbcounter: #2},#1}

\newtcolorbox{roadmap}[1][]{enhanced,breakable,colback=black!2.5,colframe=black!25,
  boxrule=0.5pt,arc=2pt,left=7pt,right=7pt,top=5pt,bottom=5pt,
  fonttitle=\bfseries\small,coltitle=black,colbacktitle=black!7,
  title={Paper Roadmap#1},fontupper=\small}

\numberwithin{equation}{section}
\numberwithin{theorem}{section}

\newcommand{\E}{\mathbb E}
\newcommand{\Prob}{\mathbb P}
\newcommand{\R}{\mathbb R}
\newcommand{\Sph}{\mathbb S}
\newcommand{\ip}[2]{\langle #1,#2\rangle}
\newcommand{\norm}[1]{\left\lVert #1\right\rVert}
\newcommand{\op}{\mathrm{op}}
\newcommand{\risk}{\mathcal R}
\newcommand{\Id}{I}
\DeclareMathOperator{\spanof}{span}
\DeclareMathOperator{\tr}{tr}
\DeclareMathOperator*{\argmin}{arg\,min}

\ShortHeadings{Learning a Hidden Index Beyond Input-Aware Feature Spans}{Rui Wang}
\firstpageno{1}

\begin{document}

\title{Learning a Hidden Index Beyond Input-Aware Feature Spans}

\author{\name Rui Wang \email wangrui@microsoft.com\\
  \addr Vancouver, BC, Canada}

\maketitle
\thispagestyle{plain}

\begin{abstract}%
Unlabeled covariate geometry can provide an informative initialization while
leaving part of the supervised target unidentified. We study single-index
models with rank-one spiked Gaussian covariates and a hidden target component
orthogonal to the spike. For normalized degree-\(k\) Hermite targets and
general \(L^2\) links \(g=\sum_{m\ge0}c_mh_m\), we compute the exact
finite-dimensional target-covariance spectrum, including radial and
lower-harmonic modes. It gives sharp population approximation bounds for
label-independent function spans of rank \(M\), including kernel ridge
regression and pooled multi-kernel selectors with exact input-distribution
knowledge. We analyze a PCA-initialized supervised moment learner with
empirical or structured rank-one covariance correction and block-medoid or
plain-mean aggregation. The finite-sample guarantees include polylogarithmic
confidence dependence for the plain mean under Gaussian noise and a
\(\kappa\)-independent structured-covariance bound. Exact proportional risk
formulas cover \(n_u<d\), and a minimax \(\Theta(d/\epsilon)\) label bound
gives a non-asymptotic \(O(d)\)-versus-\(\Omega(d^k)\) separation. Higher
Hermite modes contribute zero to the moment for unknown general links.
Stein's lemma relates the moment to one preconditioned ReLU gradient step.
Synthetic GPU experiments test the risk formulas and feature learners through
\(d=512\).
\end{abstract}


\section{Introduction}

Unlabeled covariate geometry can reveal a direction correlated with a
prediction target while leaving part of that target unidentified. We compare
a \emph{fixed, input-aware representation}, chosen from the covariate
marginal, with a \emph{label-dependent feature learner} that uses this
geometry to initialize an estimate of the hidden target direction. A
high-dimensional Gaussian single-index model lets us analyze both
finite-dimensional approximation error and proportional-asymptotic risk.

Our comparator is a label-independent \emph{function span of dimension at
most \(M\)}, with readout coefficients that may depend arbitrarily on the
labels. It includes kernel ridge regression (KRR), whose predictor lies in
the span of its \(n\) training kernel sections, and finite-width input-aware
random features. The KRR bound allows kernels without rotational invariance.
Label-based selection among \(J\) such spans has pooled rank at most \(JM\).
A sufficiently large fixed polynomial feature
map contains every target in the model, and nonlinear estimation of its
coefficients can exploit the target's low-dimensional structure.

We compute the spectrum of the target-covariance operator obtained by
averaging over the unidentified direction orthogonal to the covariate spike,
at every dimension \(d\geq4\). This gives a population approximation bound
and a corresponding failure-probability bound. Radial and lower-harmonic
components contribute at finite dimension; omitting the radial terms can
invalidate the bound even for a single feature. We also analyze a
PCA-initialized supervised moment learner. It contracts \(k-1\) copies of
the unlabeled principal component against the label and covariate, aggregates
the score vectors with a block medoid or sample mean, corrects for the
covariance, and normalizes the recovered index using the data. The spectrum
and moment analysis extend to unknown general \(L^2\) links. Stein's lemma
then relates the moment calculation to one preconditioned first-layer
gradient step of a two-layer ReLU network.

\begin{roadmap}
Section~\ref{sec:related} relates the results to the kernel,
single-index, and one-step feature-learning literature.
Sections~\ref{sec:model}--\ref{sec:spectrum} define the spiked
single-index model and prove the exact finite-dimensional target spectrum
and rank-\(M\) approximation obstruction (Figure~\ref{fig:geometry}).
Sections~\ref{sec:algorithm}--\ref{sec:upper} give the four-stage
PCA--moment learner (Figure~\ref{fig:p1-architecture}), finite-sample risk
guarantees for both block-medoid and plain-mean aggregates (including
polylogarithmic confidence via Gaussian hypercontractivity), and a
block-decomposed finite-sample guarantee for structured rank-one covariance
correction.
Sections~\ref{sec:limit}--\ref{sec:separation} derive exact
proportional-asymptotic risk formulas (valid even when \(n_u<d\)), prove a
matching minimax \(\Theta(d/\epsilon)\) label lower bound, and establish a
non-asymptotic \(O(d)\)-versus-\(\Omega(d^k)\) separation.
Section~\ref{sec:extensions} treats unknown \(L^2\) links and derives the
one-step preconditioned ReLU
gradient bridge (Figure~\ref{fig:extensions-bridge}).
Section~\ref{sec:experiments} tests the risk predictions in
764 GPU units through \(d=512\). Appendices~\ref{app:spectrum}--\ref{app:numerics}
contain the proofs and numerical summaries.
\end{roadmap}

\paragraph{Main contributions.}
\begin{enumerate}[leftmargin=*,itemsep=3pt]
\item \textbf{Exact target spectrum and rank obstruction.} We derive the
exact finite-dimensional target-covariance spectrum at every \(d\geq4\) and
degree \(k\geq2\), and generalize it to arbitrary \(L^2(\mathcal N(0,1))\)
links \(g=\sum_{m\ge0}c_mh_m\)
(Theorems~\ref{thm:spectrum} and~\ref{thm:general-link}), verified in exact
rational arithmetic on pure and mixed Gaussian chaoses
(Appendix~\ref{app:exact}). This yields sharp average-risk and
failure-probability lower bounds for arbitrary input-aware rank-\(M\) spans
and for label-based selection among \(J\) spans via pooled rank \(JM\).
\item \textbf{Finite-sample guarantees.} We construct a
PCA--moment estimator and account for finite unlabeled
initialization, covariance correction, normalization, and sign ambiguity
(Theorem~\ref{thm:upper}, Proposition~\ref{prop:mean}). Under Gaussian
noise, Bonami--Beckner hypercontractivity
(Proposition~\ref{prop:mean-hp}) gives the plain mean polylogarithmic
confidence dependence without paying the medoid's block factor, while a
block-decomposed analysis of the structured rank-one covariance correction
(Theorem~\ref{thm:structured-finite}) avoids the
\((1+\kappa)^2\) unlabeled-sample factor and certifies sublinear-\(d\) PCA
alignment for large spikes.
\item \textbf{Exact proportional asymptotics.} We derive closed-form
proportional-asymptotic risk limits for both empirical and non-oracle
outlier-debiased structured covariance corrections
(Theorems~\ref{thm:limit} and~\ref{thm:structured-limit}), including the
singular regime \(n_u<d\). The formulas prove that block-medoid robustness
costs a factor \(B\) in labels in the limit and predict measured
finite-dimensional learning curves without fitted parameters.
\item \textbf{Minimax optimality and non-asymptotic separation.} A
Fano--Varshamov--Gilbert lower bound proves that any estimator with
exact knowledge of the input distribution still requires
\(\Omega(\sigma^2d/\epsilon)\) labels (Theorem~\ref{thm:minimax}). Combined
with our upper bounds, this yields a non-asymptotic
\(O(d)\)-versus-\(\Omega(d^k)\) separation under a common high-probability
criterion for every \(d\geq\max\{4,k(k-1)+1\}\)
(Theorem~\ref{thm:separation}).
\item \textbf{Unknown general links and one-step neural gradients.} We
prove that all higher
Hermite modes \(m>k\) for arbitrary centered \(L^2\) links of information
exponent \(k\) contribute zero to the supervised moment. This gives
\(O(d/\epsilon)\) unknown-link recovery via an
\(O(1/\epsilon)\) one-dimensional link fit
(Proposition~\ref{prop:unknown-link}). Via Stein's lemma, we connect this
mechanism to a single preconditioned first-layer gradient step of
a two-layer ReLU network, identifying the need for nonzero bias for odd
information exponents (Proposition~\ref{prop:one-step-relu}).
\end{enumerate}

\paragraph{Scope and quantifiers.}
The upper and lower bounds have different quantifiers. Our upper
bounds hold \emph{for every fixed} hidden direction \(w\in\Sph^{D-1}\),
and the lower bound establishes that for every label-independent span
procedure of insufficient rank, \emph{some fixed} \(w\) exceeds the target
failure probability. In isotropic single-index learning, the information
exponent governs correlational-query and gradient complexity
\citep{benarous2021online,damian2023smoothing}, while here the spike
supplies a correlated initialization that permits linear-rate recovery.
Section~\ref{sec:experiments} tests the resulting risk predictions through
\(d=512\).

\section{Relation to existing theory}\label{sec:related}

\citet{ghorbani2019linearized} analyze high-dimensional random-feature
and kernel predictors using polynomial and spherical-harmonic structure.
\citet{ghorbani2020when} study how spiked input geometry changes
the comparison between neural networks and kernels.
\citet{mei2021generalization} develop precise spectral characterizations
of kernel and random-feature regression. Our trace argument uses the same
general spectral viewpoint, but the operator being diagonalized is the
\emph{target covariance over an unidentified direction}. The resulting
bound applies to any input-aware span of the stated rank, including
kernels without rotational invariance. It concerns population
approximation error; KRR's finite-sample risk also depends on coefficient
estimation.

\citet{mousavi2023structured} show that spiked covariance and target
alignment can improve gradient-based single-index learning, including
the role of normalization. In isotropic Gaussian single-index models,
\citet{dudeja2018learning} and \citet{mondelli2018fundamental} characterize
spectral and statistical recovery thresholds, \citet{benarous2021online}
and \citet{abbe2023sgd} govern SGD complexity through information and leap
exponents, \citet{bietti2022learning} analyze shallow networks with frozen
random biases for unknown single-index links, and \citet{ba2022high} and
\citet{damian2022neural} establish how a single large first-layer gradient
step escapes the kernel regime. We develop a
PCA--moment estimator with finite-unlabeled-sample and exact proportional
asymptotic guarantees, extend both the spectrum obstruction and moment
recovery to unknown general \(L^2\) links, and connect the contraction
mechanism to a single preconditioned first-layer ReLU gradient
step via Stein's lemma \citep{stein1981estimation}
(Section~\ref{sec:extensions}). Our gradient analysis covers this
preconditioned step; multi-step unpreconditioned SGD remains open.

The Gaussian contraction identity used by the algorithm is classical
Hermite/Wick algebra, and our high-probability plain-mean bound uses
Gaussian hypercontractivity \citep{janson1997gaussian}. The robust
aggregation step is a block-mean confidence-amplification construction,
related to the metric and geometric-median methods of
\citet{minsker2015median}. We prove the particular block-medoid bound we
use, including its constants.
The spherical-harmonic identities are standard
\citep{atkinson2012spherical}; their required normalization and integral
calculation are supplied in Appendix~\ref{app:spectrum}.
The proportional-limit analysis uses the spiked-covariance eigenvector
limit of \citet{paul2007eigenstructure} and
\citet{benaych2011eigenvalues}, together with inverse moments of the
Marchenko--Pastur law \citep{bai2010spectral}. The minimax argument is the
standard Fano--Varshamov--Gilbert construction \citep{tsybakov2009}.

The numerical KRR comparisons use the two-layer ReLU neural tangent
kernel \citep{jacot2018ntk} and polynomial kernels. Analytic ReLU
kernel calculations are related to the arc-cosine construction of
\citet{cho2009kernel}. The experiments compare these kernels, while the
span bound applies to the class of label-independent spans defined below.

\section{Model, risk, and the comparator}\label{sec:model}

Fix \(d\geq4\), an integer \(k\geq2\), a unit vector \(v\), spike
\(\kappa>0\), and alignment \(0<\rho<1\). Write \(D=d-1\) and
\[
 \Sigma=\Id_d+\kappa vv^\top,\qquad
 u_w=\rho v+\sqrt{1-\rho^2}\,w,\qquad
 w\in\Sph^{D-1}\subset v^\perp .
\]
The observations are
\begin{equation}\label{eq:model}
 X\sim N(0,\Sigma),\qquad
 Y=f_w(X)+\xi,\qquad
 f_w(x)=h_k(a_w^\top x),\qquad
 a_w=\frac{u_w}{\sqrt{1+\kappa\rho^2}},
\end{equation}
where \(h_j=\mathrm{He}_j/\sqrt{j!}\) is the probabilists' normalized
Hermite polynomial. Noise is independent of \(X\), has mean zero and
variance at most \(\sigma^2<\infty\), and is independent across samples.
The link and its degree are known. Since \(a_w^\top\Sigma a_w=1\),
\(\norm{f_w}_{L^2(P_X)}^2=1\). We measure regression-function error
\[
 \risk_w(\widehat f)=\E_{X_{\rm test}}
       [(\widehat f(X_{\rm test})-f_w(X_{\rm test}))^2],
\]
conditional on the training data and algorithmic randomness. Thus the risk
measures prediction of the regression function, with irreducible label
noise excluded.

\paragraph{Observation budget.}
The learner receives independent splits of \(n_u\) unlabeled samples and
\(n\) labeled samples.
Algorithm~\ref{alg:moment} knows \(k\) and a requested failure probability,
but does not receive \(v,\Sigma,\kappa,\rho,w\), or \(\sigma\).
These parameters determine the sufficient sample budgets in the analysis.

\paragraph{Label-independent spans.}
For the lower bound, draw \(W\) uniformly from \(\Sph^{D-1}\). Let
\(\mathcal U\) include any independent algorithmic seed and any collection
of input samples, including all labeled \emph{covariates}, but not their
labels. We even allow the comparator to know the signed \(v\),
\(\Sigma,\rho\), and \(k\). A permissible span \(S=S(\mathcal U)\) is
a measurable subspace of \(L^2(P_X)\) with dimension at most \(M\).
Conditional on the fixed model parameters, \(S\) is independent of \(W\).
The fitted function may depend arbitrarily on the labels and additional
randomness, but must lie in \(S\) almost surely. All projections and
predictors below are assumed measurable.

An input-dependent kernel \(K_{\mathcal U}\) satisfies this definition
when the output is in
\(\spanof\{K_{\mathcal U}(X_i,\cdot):1\leq i\leq n\}\); then \(M\leq n\).
Label-dependent ridge selection does not enlarge this span. A fitted
intercept adds at most one dimension. Selection among \(J\) input-only
kernel families is covered by their pooled rank, at most \(Jn\)
(Corollary~\ref{cor:pooled}), so the selector's rank bound uses \(Jn\).
A fixed \(\Theta(d^k)\)-dimensional polynomial feature space can contain
all the targets and support nonlinear coefficient estimation.

\paragraph{Whitened alignment.}
The change of variables \(Z=\Sigma^{-1/2}X\) is used only in the analysis.
In these coordinates the unit target index is
\begin{equation}\label{eq:lambda}
 \Sigma^{1/2}a_w=c\,v+\sqrt{1-c^2}\,w,\qquad
 \lambda:=c^2=\frac{(1+\kappa)\rho^2}{1+\kappa\rho^2}.
\end{equation}
The squared whitened alignment is \(\lambda\), whereas \(\rho^2\) is the
original alignment. The input marginal identifies the spike subspace and
leaves \(W\) unidentified.

\section{An exact finite-dimensional span bound}\label{sec:spectrum}

Let \(N_{D,j}\) be the dimension of the degree-\(j\) spherical
harmonics on \(\Sph^{D-1}\):
\[
 N_{D,j}=\binom{D+j-1}{j}-\binom{D+j-3}{j-2},
\]
where the second binomial is zero for \(j<2\). Empty products equal one.

\begin{theorem}[Exact spectrum and rank constraint]\label{thm:spectrum}
The positive eigenvalues of the uncentered operator
\(T=\E_W[f_W\otimes f_W]\) on \(L^2(P_X)\) are the positive members of
\begin{equation}\label{eq:eigenvalues}
 \eta_j=
 \sum_{r=0}^{\lfloor(k-j)/2\rfloor}
 \frac{k!\lambda^{k-j-2r}(1-\lambda)^{j+2r}}
 {(k-j-2r)!\,2^r r!\,
       \prod_{a=0}^{j+r-1}(D+2a)},\qquad 0\leq j\leq k,
\end{equation}
with multiplicity \(N_{D,j}\), adding multiplicities when values coincide.
They obey \(\sum_{j=0}^k N_{D,j}\eta_j=1\). Let
\(\nu_1\geq\nu_2\geq\cdots\geq0\) denote this multiset in decreasing
order, extended by zeros. Every permissible rank-\(M\) predictor satisfies
\begin{equation}\label{eq:rank-bound}
 \E_{W,\mathrm{data}}\risk_W(\widehat f)
 \ \geq\ L_M:=1-\sum_{\ell=1}^M\nu_\ell .
\end{equation}
Moreover, \(L_M\) equals the minimum, over deterministic rank-\(M\)
spans, of the average \emph{best population approximation} error.
This equality allows oracle projection coefficients and does not
assert learnability of those coefficients from \(M\) labels.
\end{theorem}

\begin{proof}[Proof outline]
The Hermite identity gives
\(\ip{f_w}{f_{w'}}_{L^2(P_X)}
 =[\lambda+(1-\lambda)\ip{w}{w'}]^k\).
The nonzero spectrum of \(T\) therefore equals that of this zonal
kernel on the hidden-direction sphere. Funk--Hecke diagonalization and
an explicit beta integral give~\eqref{eq:eigenvalues}, including all
lower harmonic degrees. Conditional on \(S\), the expected captured
energy is \(\tr(P_ST)\), bounded by the largest \(M\) eigenvalues.
The full proof, with normalizations, is in
Appendix~\ref{app:spectrum}.
\end{proof}

\begin{corollary}[Failure probability and the high-degree obstruction]
\label{cor:failure}
For \(0<\epsilon<1\),
\begin{equation}\label{eq:failure-lower}
 \Prob_{W,\mathrm{data}}\{\risk_W(\widehat f)>\epsilon\}
 \geq \left(\frac{L_M-\epsilon}{1-\epsilon}\right)_+ .
\end{equation}
In particular, some fixed \(w\) has at least this failure probability.
Also,
\begin{equation}\label{eq:top-harmonic}
 L_M\geq \eta_k(N_{D,k}-M)_+,\qquad
 \eta_k=\frac{k!(1-\lambda)^k}{\prod_{a=0}^{k-1}(D+2a)}.
\end{equation}
The total weight of the top harmonic block is explicit:
\begin{equation}\label{eq:top-weight}
 N_{D,k}\eta_k=(1-\lambda)^k\prod_{a=0}^{k-2}\frac{D+a-1}{D+2a}
 \ \geq\ (1-\lambda)^k\left(1-\frac{k(k-1)}{2D}\right),
\end{equation}
so \(N_{D,k}\eta_k\geq(1-\lambda)^k/2\) whenever \(D\geq k(k-1)\), and
\(N_{D,k}\eta_k\to(1-\lambda)^k\) as \(D\to\infty\).
\end{corollary}

The probability bound uses \(A(W,S)=\norm{f_W-P_Sf_W}^2\in[0,1]\), even
though the fitted predictor's risk can be unbounded. Since \(\E A\geq L_M\),
\(\E A\leq\epsilon+(1-\epsilon)\Prob(A>\epsilon)\), and
\(\risk_W(\widehat f)\geq A\). The rank bound on the degree-\(k\)
eigenspace proves~\eqref{eq:top-harmonic}; the product
form~\eqref{eq:top-weight} is derived in Appendix~\ref{app:spectrum}.

\begin{corollary}[Label-based selection among spans]\label{cor:pooled}
Let \(S_1,\ldots,S_J\) be permissible spans, each of rank at most \(M\),
constructed from the same label-independent information \(\mathcal U\).
Suppose a procedure uses the labels in any way to choose an index
\(\widehat\jmath\) and then returns a function in \(S_{\widehat\jmath}\).
Its output lies in the permissible span \(S_1+\cdots+S_J\) of rank at most
\(JM\). Theorem~\ref{thm:spectrum} and Corollary~\ref{cor:failure} therefore
hold with \(M\) replaced by \(JM\). In particular, label-based selection
among \(J\) fixed input-aware kernels with \(n\) training sections each is
covered with rank \(Jn\).
\end{corollary}

The sum of the spans is label independent and contains the selected output.
The minimum of separately measured thresholds of \(J\) procedures is a
descriptive statistic: each individual procedure faces the rank-\(n\)
obstruction. A deployable selector that uses labels to choose among them
faces only the rank-\(Jn\) obstruction.

\paragraph{Population approximation and label complexity.}
The leading-eigenvector span attains \(L_M\) using oracle population
projection coefficients. Thus \(L_M\) and the derived threshold
\(M_{\min}\) below are \emph{necessary representation ranks}. Estimating
the projection coefficients from labels introduces a separate statistical
error. Appendix~\ref{app:exact} verifies the spectrum
in exact rational arithmetic, including multiplicities and cases where
lower-degree eigenvalues exceed higher-degree ones.

\begin{figure}[t]
\centering
\includegraphics[width=\linewidth]{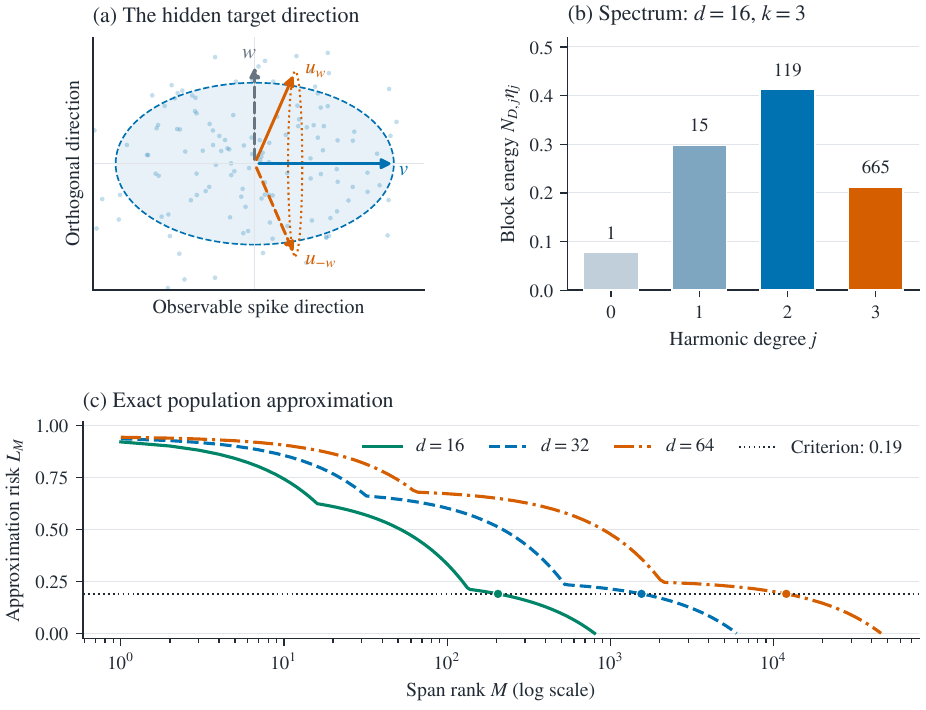}
\caption{The covariate spike leaves an orthogonal target component unidentified.
(a) A planar section of the spiked covariates and two possible target
indices, with \(\kappa=2\) and \(\rho=0.4\).
(b) Exact harmonic block energies \(N_{D,j}\eta_j\) at \(d=16,k=3\);
numbers above the bars give the block dimensions \(N_{D,j}\).
(c) Exact population approximation risk \(L_M\) for \(d\in\{16,32,64\}\).
Circles mark the necessary ranks \(M_{\min}\) at criterion
\(\epsilon+(1-\epsilon)\delta=0.19\).}
\label{fig:geometry}
\end{figure}

\paragraph{Radial terms at finite dimension.}
For \(k=2\), the three eigenvalues are
\[
 \eta_0=\lambda^2+\frac{(1-\lambda)^2}{D},\qquad
 \eta_1=\frac{2\lambda(1-\lambda)}D,\qquad
 \eta_2=\frac{2(1-\lambda)^2}{D(D+2)}.
\]
At \(\lambda=0\), the normalized radial feature
\[
 g(Z)=\frac{\norm{Z_\perp}^2-D}{\sqrt{2D}}
\]
has correlation \(1/\sqrt D\) with every target
\(h_2(w^\top Z_\perp)\). Its optimal approximation error is \(1-1/D\),
exactly the rank-one bound. Replacing this by \(1-1/N_{D,2}\) is false:
at \(d=10\), the respective values are \(8/9\) and \(43/44\).
For \(k=3\),
\[
\begin{aligned}
 \eta_0&=\lambda^3+3\lambda(1-\lambda)^2/D,\\
 \eta_1&=3\lambda^2(1-\lambda)/D+
                  3(1-\lambda)^3/[D(D+2)],\\
 \eta_2&=6\lambda(1-\lambda)^2/[D(D+2)],\\
 \eta_3&=6(1-\lambda)^3/[D(D+2)(D+4)].
\end{aligned}
\]
The cubic trace contribution belongs to a degree-one harmonic
eigenspace. One must sort eigenvalues numerically or analytically;
harmonic degree alone does not determine their order.
Figure~\ref{fig:geometry} shows the covariate cone, harmonic spectrum,
and resulting \(\Omega(d^k)\) rank requirement.

\section{The PCA--moment feature learner}\label{sec:algorithm}

We form the supervised moment in the original input coordinates.
For any fixed unit \(h\), independent of those samples,
\begin{equation}\label{eq:moment-identity}
 \E[Y(h^\top X)^{k-1}X]
 =\sqrt{k!}\,(h^\top\Sigma a_w)^{k-1}\Sigma a_w.
\end{equation}
This identity contracts the order-\(k\) Gaussian signal against \(k-1\)
copies of the initializer and gives a direction aligned with
\(\Sigma a_w\). The proof uses the joint Gaussian generating function in
Appendix~\ref{app:moment}. Figure~\ref{fig:p1-architecture} shows the
initialization, supervised moment, aggregation, and covariance correction
of Algorithm~\ref{alg:moment}.

\begin{figure}[t]
\centering
\includegraphics[width=\linewidth]{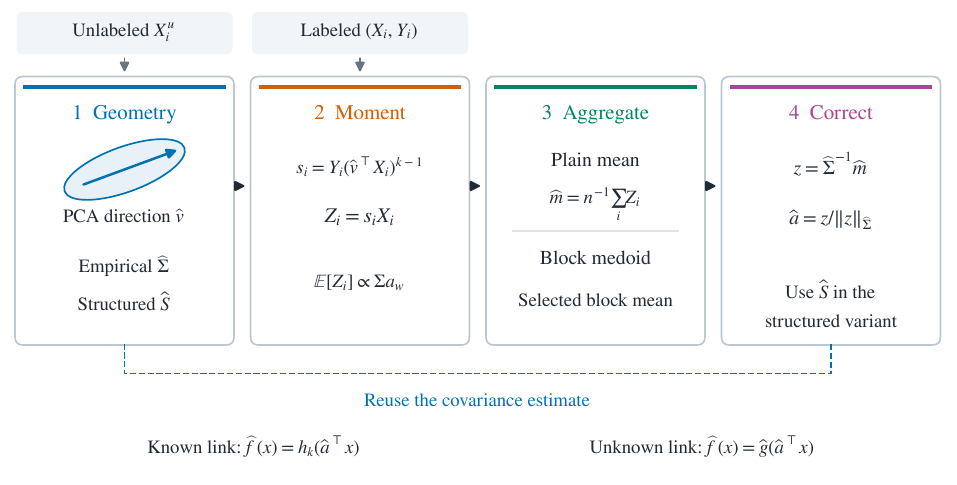}
\caption{The PCA--moment learner uses independent data splits for geometric
initialization and supervised score estimation. Stages 1--4 estimate the
PCA direction and covariance, form \(Z_i=Y_i(\widehat v^\top X_i)^{k-1}X_i\),
choose a plain mean or block medoid, and correct and normalize the index.
The diagram uses \(\|z\|_{\widehat\Sigma}^2=z^\top\widehat\Sigma z\);
the structured variant replaces \(\widehat\Sigma\) by \(\widehat S\).
The estimated index feeds either the known Hermite link or a learned
one-dimensional link.}
\label{fig:p1-architecture}
\end{figure}

\begin{algbox}[label={alg:moment}]{PCA-initialized robust moment learning}
\textbf{Inputs:} independent unlabeled data \(X_1^u,\ldots,X_{n_u}^u\);
labeled data \((X_i,Y_i)_{i=1}^n\); degree \(k\); failure parameter
\(\gamma\in(0,1)\).
\begin{enumerate}[leftmargin=*,itemsep=2pt]
\item Compute
\(\widehat\Sigma=n_u^{-1}\sum_iX_i^u(X_i^u)^\top\).
If it is not positive definite, declare failure.
Let \(\widehat v\) be a unit top eigenvector, of either sign.
\item Set \(B=2\lceil4\log(2/\gamma)\rceil+1\) and
\(t=\lfloor n/B\rfloor\). Require \(n\geq2B\).
Partition the first \(Bt\) labeled observations into \(B\) equal blocks.
The remaining \(n-Bt\) labels are discarded but counted in the budget.
\item Form \(Z_i=Y_i(\widehat v^\top X_i)^{k-1}X_i\), and the block
means \(m_1,\ldots,m_B\).
\item Choose
\[
 j_*=\argmin_{1\leq j\leq B}
       \operatorname{median}_{1\leq\ell\leq B}\norm{m_j-m_\ell};
 \qquad \widehat m=m_{j_*}.
\]
Include self-distances and resolve ties by smallest block index.
\item Solve \(\widehat\Sigma z=\widehat m\). If
\(z^\top\widehat\Sigma z=0\), declare failure. Otherwise return
\[
 \widehat a=\frac{z}{\sqrt{z^\top\widehat\Sigma z}},\qquad
 \widehat f(x)=h_k(\widehat a^\top x).
\]
\end{enumerate}
\smallskip
\footnotesize\emph{Note:} The algorithm estimates the principal direction,
covariance, moment, and normalization from the two supplied data splits.
\end{algbox}

The sign ambiguity of PCA costs no extra labels here. If \(k\) is odd,
the scalar in~\eqref{eq:moment-identity} is nonnegative for either
initializer sign. If \(k\) is even, changing the sign changes the
estimated index sign, but not the even predictor.
The inverse covariance correction maps the raw mean's target
\(\Sigma a_w\) back to \(a_w\). The algorithm also estimates the
normalization from the data, and the risk bound includes this error.

\paragraph{Plain-mean variant.}
Algorithm~\ref{alg:moment}\('\) replaces steps 2--4 by
\(\widehat m=n^{-1}\sum_{i=1}^nZ_i\) and uses every label.
Proposition~\ref{prop:mean} gives it a finite-sample guarantee with
polynomial rather than logarithmic confidence dependence, and
Theorem~\ref{thm:limit} gives the exact limiting risk of both variants.

\paragraph{Initialization and covariance accuracy.}
The unlabeled split serves two purposes: a principal direction with
nontrivial overlap, and an empirical covariance that is invertible and
accurate in operator norm. The second is strictly stronger. At
\(n_u<d\), a top eigenvector exists and can correlate with \(v\) above
the spiked-covariance threshold, but \(\widehat\Sigma\) is singular and
Algorithm~\ref{alg:moment} declares failure. The \(O(d)\) unlabeled requirement in Theorem~\ref{thm:upper} ensures
both initialization and stable correction. A structured correction that inverts only
\(I+\widehat\kappa\widehat v\widehat v^\top\) avoids singularity and removes
the \((1+\kappa)^2\) unlabeled-budget factor (Theorem~\ref{thm:structured-finite}).

A dense implementation takes
\(O(n_ud^2+d^3+nd+B^2d)\) arithmetic operations. Wall-clock comparisons
also depend on the implementation and parameter regime. The implementation
and theorem assume a known zero input mean.

\section{Finite-sample prediction guarantee}\label{sec:upper}

The bound uses the following constants. Let \(G\sim N(0,1)\), let \(m_p=\E G^p\) for even \(p\geq0\),
and define
\begin{align}
 V_k&=(\E h_k(G)^6)^{1/3}(15m_{6k-6})^{1/3}
                 +(3m_{4k-4})^{1/2},\label{eq:Vk}\\
 H_j&=\frac1{\sqrt{j!}}\sum_{\ell=0}^{\lfloor j/2\rfloor}
       \frac{j!\,2^{j-2\ell}m_{4(j-2\ell)}^{1/4}}
                 {2^\ell\ell!(j-2\ell)!},\qquad
 L_k=3^{1/4}\sqrt{k}\,H_{k-1}.\label{eq:Lk}
\end{align}
The constants in~\eqref{eq:Vk} and~\eqref{eq:Lk} are finite and depend
only on the degree; the analysis treats \(k\) as fixed.

\begin{theorem}[Finite-data guarantee]\label{thm:upper}
Consider~\eqref{eq:model} and Algorithm~\ref{alg:moment}. Put
\[
 t_0=d\log9+\log(4/\gamma),\qquad
 e=4(1+\kappa)\left(\sqrt{\frac{t_0}{n_u}}+\frac{t_0}{n_u}\right),
\]
and, with \(B\) as in the algorithm, put
\[
 V=V_k(1+\sigma^2)(1+\kappa)^k d,\qquad
 A_{\min}=\sqrt{k!}(\rho/2)^{k-1},\qquad
 r_n=12\sqrt{\frac{VB}{n}},\qquad
 \zeta=e+\frac{r_n}{A_{\min}}.
\]
If \(n\geq2B\), \(e\leq\kappa\rho/8\), and \(\zeta\leq1/8\), then,
for every fixed \(w\), with probability at least \(1-\gamma\), the
algorithm returns a predictor and
\begin{equation}\label{eq:risk-upper}
 \risk_w(\widehat f)\leq64L_k^2\zeta^2 .
\end{equation}
The probability includes both data splits and the noise.
No conclusion about a finite expected risk on the complement event
is needed for this statement.
\end{theorem}

\begin{proof}[Proof outline]
A Gaussian covariance bound gives
\(\norm{\widehat\Sigma-\Sigma}_{\op}\leq e\).
An elementary eigenvector perturbation calculation then gives
\(\min_\pm\norm{\widehat v\mp v}\leq2e/\kappa\), ensuring
\(|\widehat v^\top\Sigma a_w|\geq\rho/2\).
Conditional on the unlabeled data, the scores in
\eqref{eq:moment-identity} are independent and have total variance
at most \(V\). The block medoid has error at most \(r_n\) except
on an event of conditional probability at most \(\gamma/2\).
Inverse-covariance and empirical-normalization perturbations give an
index error at most \(8\zeta\) in population whitened coordinates,
up to a prediction-irrelevant sign. The polynomial \(L^2\)-Lipschitz
bound \(L_k\) converts this into~\eqref{eq:risk-upper}.
Appendices~\ref{app:covariance}--\ref{app:upper} prove every step.
\end{proof}

\begin{corollary}[Sufficient budgets]\label{cor:budgets}
For \(0<\epsilon\leq1\), define
\(\tau=\min\{\kappa\rho/8,\sqrt{\epsilon}/(16L_k)\}\).
It suffices to take
\begin{equation}\label{eq:explicit-budgets}
 n_u\geq\frac{64(1+\kappa)^2t_0}{\tau^2},\qquad
 n\geq\max\left\{2B,\frac{36864L_k^2VB}{A_{\min}^2\epsilon}\right\}
\end{equation}
to obtain risk at most \(\epsilon\) with probability at least
\(1-\gamma\), uniformly over fixed \(w\).
Consequently sufficient orders are
\begin{align}
 n_u&\geq C_k(1+\kappa)^2
       (d+\log(1/\gamma))
       \max\{(\kappa\rho)^{-2},\epsilon^{-1}\},\label{eq:nu-order}\\
 n&\geq C'_k
       \frac{(1+\sigma^2)(1+\kappa)^k
                    d\log(2/\gamma)}
            {\rho^{2k-2}\epsilon}.\label{eq:n-order}
\end{align}
\end{corollary}

The budgets in~\eqref{eq:explicit-budgets} and the orders
in~\eqref{eq:nu-order}--\eqref{eq:n-order} are conservative sufficient
conditions for prediction. Stable inverse-covariance correction requires
more unlabeled data than nonzero PCA overlap alone. The optimal dependence
on \(\kappa,\rho,k,\epsilon\) remains open.

\begin{proposition}[Plain-mean guarantee]\label{prop:mean}
Use Algorithm~\ref{alg:moment}\('\) with \(e,V,A_{\min}\) as in Theorem~\ref{thm:upper},
and put
\[
 r'_n=\sqrt{\frac{2V}{\gamma n}},\qquad \zeta'=e+\frac{r'_n}{A_{\min}}.
\]
If \(e\leq\kappa\rho/8\) and \(\zeta'\leq1/8\), then for every fixed \(w\),
with probability at least \(1-\gamma\), the algorithm returns a predictor and
\(\risk_w(\widehat f)\leq64L_k^2\zeta'^2\). It suffices to take \(n_u\) as
in~\eqref{eq:explicit-budgets} and
\begin{equation}\label{eq:mean-budget}
 n\geq\frac{512L_k^2V}{\gamma A_{\min}^2\epsilon}.
\end{equation}
\end{proposition}

The proof replaces Lemma~\ref{lem:medoid} by Chebyshev's inequality
(Appendix~\ref{app:moment}). When the \(2B\) term is inactive, the ratio
of the two sufficient label budgets is exactly
\(n_{\rm medoid}/n_{\rm mean}=72B\gamma\). At \(\gamma=0.05\) (\(B=31\)),
this ratio is \(111.6\). The medoid budget is smaller only for
\(\gamma<1.8\times10^{-4}\). The medoid gives logarithmic confidence dependence under a second-moment
assumption, with a large constant at moderate confidence levels. Under
Gaussian noise, hypercontractivity also gives the plain mean polylogarithmic
confidence dependence.

\begin{proposition}[Plain-mean hypercontractivity bound]\label{prop:mean-hp}
Assume Gaussian noise \(\xi_i\sim N(0,\sigma^2)\) in~\eqref{eq:model}
and use Algorithm~\ref{alg:moment}\('\). With \(e,V,A_{\min}\) as in
Theorem~\ref{thm:upper}, set \(p=\max\{2,\log(2/\gamma)\}\) and
\[
 r_n^{\rm hp}=e(p-1)^k\sqrt{\frac{V}{n}},\qquad
 \zeta^{\rm hp}=e+\frac{r_n^{\rm hp}}{A_{\min}}.
\]
If \(e\leq\kappa\rho/8\) and \(\zeta^{\rm hp}\leq1/8\), then for every
fixed \(w\), with probability at least \(1-\gamma\), Algorithm~\ref{alg:moment}\('\)
returns a predictor satisfying \(\risk_w(\widehat f)\leq64L_k^2(\zeta^{\rm hp})^2\).
In particular, it suffices to take \(n_u\) as in~\eqref{eq:explicit-budgets}
and
\begin{equation}\label{eq:mean-hp-budget}
 n\geq\frac{256\,e^2(p-1)^{2k}L_k^2V}{A_{\min}^2\epsilon}
 =\Theta_k\!\left(\frac{(1+\sigma^2)(1+\kappa)^k d\,(\log(2/\gamma))^{2k}}{\rho^{2k-2}\epsilon}\right).
\end{equation}
\end{proposition}

The proof (Appendix~\ref{app:moment}) applies Bonami--Beckner Gaussian
hypercontractivity \citep[Theorem~5.10]{janson1997gaussian} to each
coordinate of the degree-\(2k\) score chaos and Minkowski's inequality in
\(L^{p/2}\). At \(\gamma=0.05\), the squared aggregation prefactor
\(e^2(p-1)^{2k}\) is \(386.3\) for \(k=2\) and \(2792.7\) for \(k=3\),
against \(144B=4464\) for the block medoid, an \(11.6\times\) and
\(1.6\times\) improvement over Theorem~\ref{thm:upper} while retaining
polylogarithmic confidence dependence (and beating Chebyshev's \(2/\gamma\)
for small \(\gamma\)). Thus the plain-mean estimator that crosses
\(M_{\min}\) in Section~\ref{sec:experiments} carries a high-probability
\(O(d/\epsilon)\) separation guarantee under Gaussian noise without paying
the medoid's factor \(B\). Algorithm~\ref{alg:moment} retains logarithmic confidence
dependence under heavy-tailed finite-variance noise.

\begin{theorem}[Finite-sample structured covariance guarantee]\label{thm:structured-finite}
Replace step~5 of Algorithm~\ref{alg:moment} (or~\ref{alg:moment}\('\)) by the structured covariance
\(\widehat S=I+\widehat\kappa\,\widehat v\widehat v^\top\) with
\(\widehat\kappa=\max\{0,\lambda_{\max}(\widehat\Sigma)-1\}\). Set
\(D=d-1\), \(t_1=\log(12/\gamma)\), \(t_2=D\log9+\log(12/\gamma)\),
\[
 \delta_1=2\sqrt{\frac{t_1}{n_u}}+\frac{2t_1}{n_u},\qquad
 \delta_2=\sqrt{1+\delta_1}\,\frac{\sqrt D+\sqrt{2t_1}}{\sqrt{n_u}},\qquad
 \delta_3=4\left(\sqrt{\frac{t_2}{n_u}}+\frac{t_2}{n_u}\right),
\]
and \(E_{\rm sp}=(1+\kappa)\delta_1+\sqrt{1+\kappa}\,\delta_2+\delta_3\).
Assume \(E_{\rm sp}+\delta_3\leq\kappa/2\), and define
\[
 s_{\rm pca}=\frac{2\sqrt{1+\kappa}\,\delta_2}{\kappa},\qquad
 e_{\rm str}=\delta_1+\frac{\delta_2}{\sqrt{1+\kappa}}+\frac{\delta_3}{1+\kappa}
             +s_{\rm pca}^2+3\delta_2+6\frac{1+\kappa}{\kappa}\delta_2^2.
\]
Then, on an unlabeled event of probability at least \(1-\gamma/2\),
\(\widehat S\succeq I\) is strictly positive definite,
\(\sin\angle(\widehat v,v)\leq s_{\rm pca}\), and
\(\norm{\Sigma^{-1/2}\widehat S\Sigma^{-1/2}-I}_{\op}\leq e_{\rm str}\).
If additionally \(s_{\rm pca}\leq\min\{\tfrac12,\tfrac14\rho\sqrt{1+\kappa}\}\)
and \(\zeta_{\rm str}=e_{\rm str}+r_n/A_{\min}\leq1/8\) (with \(r_n\) from
Theorem~\ref{thm:upper}, Proposition~\ref{prop:mean}, or
Proposition~\ref{prop:mean-hp}), then for every fixed \(w\), with
probability at least \(1-\gamma\),
\(\risk_w(\widehat f^{\rm str})\leq64L_k^2\zeta_{\rm str}^2\).
\end{theorem}

In Theorem~\ref{thm:structured-finite}, proved in
Appendix~\ref{app:structured-finite}, the spike factors in the whitened
operator error \(e_{\rm str}\), \(\kappa/\sqrt{1+\kappa}\) and
\(s_{\rm pca}\), cancel in the cross term \(3\delta_2\). This removes
the \((1+\kappa)^2\) factor
of~\eqref{eq:nu-order}: for \(\kappa\geq1\), obtaining
\(e_{\rm str}\leq\sqrt\epsilon/(16L_k)\) requires only
\(n_u=O_k((d+\log(1/\gamma))/\epsilon)\), independent of \(\kappa\). The PCA alignment condition
\(E_{\rm sp}+\delta_3\leq\kappa/2\) and \(s_{\rm pca}\leq\rho/4\) requires
only \(n_u=O(d/(\kappa\rho^2)+d/\kappa+\log(1/\gamma))\), which permits \(n_u<d\) for large \(\kappa\). The residual bulk-spike term
\(\widehat\kappa\sin^2\theta\asymp\kappa\cdot d/(\kappa n_u)=d/n_u\) in
\(e_{\rm str}\) explains why driving risk \(\epsilon\to0\) still requires
\(n_u\gtrsim d/\epsilon\) even at arbitrarily strong spikes, matching the
finite risk floor of Section~\ref{sec:structured-limit} at fixed
\(n_u/d\).

\paragraph{Sources of the conservative constants.}
At \(\kappa=2,\rho=0.4,\sigma=0.5,\gamma=0.05,\epsilon=0.1\), and
\(d=512\), the sufficient medoid budget~\eqref{eq:explicit-budgets} is
\(1.15\times10^{15}\) labels for \(k=2\) and \(2.09\times10^{19}\) for
\(k=3\). The exact limiting thresholds of Theorem~\ref{thm:limit} are
\(1.13\times10^6\) and \(1.24\times10^7\).
Table~\ref{tab:ledger} in Appendix~\ref{app:numerics} factors the ratio
into five sources: aggregation (\(144B\) versus the sharp \(B\), a factor
\(145\)), normalization and budget splitting (\(256\)), the Hermite
Lipschitz constant (\(L_k^2\) versus \(k\): \(12\) and \(167\)), the score
second-moment bound (\(81\) and \(363\)), and the amplitude lower bound
\(A_{\min}\) versus its population value (\(26\) and \(714\)). The gap reflects the product of worst-case moment and perturbation bounds
across these steps.

\section{Sharp proportional asymptotics}\label{sec:limit}

To describe risk at sample sizes proportional to dimension, we derive its
exact limit as the sample sizes and dimension grow together. Fix \(k,\kappa,\rho\) and a noise law
with mean zero, variance \(\sigma^2\), and finite fourth moment. Let
\(d\to\infty\) with
\[
 n/d\to c\in(0,\infty),\qquad n_u/d\to c_u\in(1,\infty),\qquad
 \kappa^2>1/c_u .
\]
Put \(y=1/c_u\), let \(G_1,G_2,G_3\) be independent standard Gaussians, and
define
\begin{gather*}
 o^2=\frac{1-y/\kappa^2}{1+y/\kappa},\qquad
 \tau_1=o\sqrt{1+\kappa},\qquad \tau_2=\sqrt{1-o^2},\\
 \Gamma_k=\frac{\E\big[\{h_k(\sqrt\lambda G_1+\sqrt{1-\lambda}G_2)^2
       +\sigma^2\}(\tau_1G_1+\tau_2G_3)^{2k-2}\big]}
      {k!\,(\tau_1\sqrt\lambda)^{2k-2}},\\
 \Psi_k(r)=\E h_k(rG_1)^2
 =\sum_{i=0}^{\lfloor k/2\rfloor}\frac{k!}{i!^2(k-2i)!}
   r^{2k-4i}\Big(\frac{r^2-1}2\Big)^{2i}.
\end{gather*}
Here \(o^2\) is the limiting squared PCA overlap
\citep{paul2007eigenstructure}. \(\Gamma_k\) is the per-coordinate score
variance divided by the squared moment amplitude, so it is a
noise-to-signal ratio of the supervised moment. Define
\begin{equation}\label{eq:limit-risk}
 R_\infty(c,c_u)=\Psi_k\Big(\frac1{1-y}\Big)
   -2\Big[(1-y)\Big(1+\frac{\Gamma_k}{c}\Big)\Big]^{-k/2}+1 .
\end{equation}

\begin{theorem}[Exact proportional limit]\label{thm:limit}
Let \(B\geq1\) be a fixed odd integer, and let \(\widehat f_B\) be
Algorithm~\ref{alg:moment} with \(B\) blocks, where \(B=1\) is Algorithm~\ref{alg:moment}\('\). For every
sequence of fixed hidden directions \(w=w_d\),
\[
 \risk_w(\widehat f_B)\ \longrightarrow\ R_\infty(c/B,\,c_u)
 \qquad\text{in probability}.
\]
\end{theorem}

\begin{proof}[Proof outline]
In whitened coordinates the output direction is
\(u\propto C^{-1}(a+q)\), where \(C\) is a standard Wishart matrix divided
by \(n_u\), \(a\) is the unit target index, and \(q\) is the aggregate's
score error divided by the moment amplitude. Rotation invariance shows that
the score covariance is a multiple of the identity outside a
three-dimensional subspace. Conditional quadratic-form concentration then
gives \(q^\top C^{-r}q\to(\Gamma_kB/c)\mu_r\), where
\(\mu_1=(1-y)^{-1}\) and \(\mu_2=(1-y)^{-3}\) are inverse
Marchenko--Pastur moments, and \(a^\top C^{-r}a\to\mu_r\). Two exact
identities, \(\E[h_k(u^\top G)h_k(a^\top G)]=(a^\top u)^k\) and
\(\E h_k(u^\top G)^2=\Psi_k(\norm u)\), make the risk a continuous function
of \(\norm u\) and \(a^\top u\). For the medoid, every one of the \(B\)
block means has the same limit, so the selected one does as well.
Appendix~\ref{app:limit} gives the details.
\end{proof}

\begin{corollary}[Thresholds and the price of robustness]\label{cor:price}
\(R_\infty(c,c_u)\) is strictly decreasing in \(c\), from
\(R_\infty(0^+,c_u)=\Psi_k(1/(1-y))+1\) down to the covariance-estimation floor
\(R_\infty(\infty,c_u)=\Psi_k(1/(1-y))-2(1-y)^{-k/2}+1\). For
\(R_\infty(\infty,c_u)<\epsilon<R_\infty(0^+,c_u)\), let
\(c^\star_B(\epsilon)\) solve
\(R_\infty(c/B,c_u)=\epsilon\). Then the limiting label threshold of
\(\widehat f_B\) is \(c^\star_B(\epsilon)d\), and
\(c^\star_B(\epsilon)=Bc^\star_1(\epsilon)\) for every fixed \(c_u\). As
\(y\to0\) and \(\Gamma_k/c\to0\),
\[
 R_\infty(c/B,c_u)=k\Big(\frac{B\Gamma_k}{c}+y\Big)
   +O\Big(\Big(\frac{B\Gamma_k}{c}+y\Big)^2\Big).
\]
\end{corollary}

Thus the robust block medoid costs exactly a factor \(B\) in labels,
asymptotically. At finite \(d\), the median-distance selection can prefer a
more central block. That gain vanishes in the limit because the errors of
all \(B\) blocks concentrate around the same value. The formula also
separates the two information sources: \(\Gamma_k/c\) is label noise in
the supervised moment, and \(y\) is the price of covariance estimation.
Figure~\ref{fig:limit} and Section~\ref{sec:experiments} compare
\eqref{eq:limit-risk} with the completed simulations.

\subsection{A spike-aware correction below the covariance-inversion threshold}
\label{sec:structured-limit}

The inverse in Algorithm~\ref{alg:moment} requires \(n_u\geq d\). In the rank-one model,
the top PCA eigenpair supplies a non-oracle, positive-definite substitute.
Write \(\ell=\lambda_{\max}(\widehat\Sigma)\), \(y_d=d/n_u\), and define
\[
 \widehat\kappa_{\rm out}=
 \begin{cases}
 \frac12\{t_d+\sqrt{t_d^2-4y_d}\}, &
       \ell>(1+\sqrt{y_d})^2,\quad t_d=\ell-1-y_d,\\
 0,&\text{otherwise}.
 \end{cases}
 \qquad
 \widehat S=I+\widehat\kappa_{\rm out}\widehat v\widehat v^\top .
\]
The structured variant computes the top eigenvector in step 1 without
requiring \(\widehat\Sigma\) to be invertible, and replaces step 5 by
\(z=\widehat S^{-1}\widehat m\) and
\(\widehat a=z/\sqrt{z^\top\widehat S z}\). The labeled moment and
aggregation steps are unchanged.
The estimator uses the data and the specified unit bulk variance.
The rank-one inverse is
\(\widehat S^{-1}=I-\widehat\kappa_{\rm out}
 (1+\widehat\kappa_{\rm out})^{-1}\widehat v\widehat v^\top\).

For the following theorem let \(c=n/d\to c_0\in(0,\infty)\) and
\(y_d\to y\in(0,\kappa^2)\); unlike Theorem~\ref{thm:limit}, \(y\) may
exceed one. Define \(o^2\) and \(\Gamma_k\) as above with this value of
\(y\), and set \(A_0=1+\kappa\rho^2\), \(\eta=\kappa/(1+\kappa)\),
\[
 p=\frac{o^2(1+\kappa)^2\rho^2}{A_0},\quad
 b_2=\frac{(1+\kappa)^2\rho^2+1-\rho^2}{A_0},\quad
 b_\Sigma=\frac{(1+\kappa)^3\rho^2+1-\rho^2}{A_0},
\]
\[
 C=b_2-\eta p,\qquad
 T=b_\Sigma-2\eta(1+\kappa)p
       +\eta^2(1+\kappa o^2)p,\qquad
 Q_B=\Gamma_k B/c_0 .
\]

\begin{theorem}[Risk of non-oracle spike correction]
\label{thm:structured-limit}
Under the assumptions of Theorem~\ref{thm:limit} except that
\(n_u/d\to1/y>0\) and \(\kappa^2>y\), the structured variant with any
fixed odd number \(B\geq1\) of blocks satisfies
\begin{equation}\label{eq:structured-risk}
 \risk_w(\widehat f^{\rm str}_B)\ \longrightarrow\
 \Psi_k\!\left(\sqrt{\frac{T+Q_B}{C+Q_B}}\right)
  -2\left(\frac{C}{\sqrt{C+Q_B}}\right)^k+1
 \quad\text{in probability}.
\end{equation}
The limit holds for every sequence of fixed hidden directions. The
estimator remains well-defined for \(n_u<d\), where Algorithm~\ref{alg:moment}'s
empirical inverse does not exist.
\end{theorem}

The outlier eigenvalue converges to
\((1+\kappa)(1+y/\kappa)\), so the inversion above consistently
estimates \(\kappa\); the PCA direction retains only squared overlap
\(o^2\). Equation~\eqref{eq:structured-risk} keeps both effects. For the paper's \(k=2,\kappa=2,\rho=0.4,\sigma=0.5\) setting at \(c=1000\),
its limiting risk is \(0.514\) at \(n_u/d=2\), versus \(17.52\) for the
empirical inverse limit, and \(0.111\) versus \(0.476\) at \(n_u/d=8\).
At \(n_u/d=0.5\), the structured formula is finite (\(2.12\)) while the
empirical inverse is undefined; Section~\ref{sec:gpu-extensions} verifies
these predictions across 44 GPU configurations at \(d\in\{256,512\}\).
These risk comparisons apply to the stated parameters. Residual
spike-direction error can make the risk nonmonotone: at some parameter
values, additional supervised score noise decreases risk.

\section{Optimality of the linear label rate}\label{sec:minimax}

The upper bounds use \(O(d/\epsilon)\) labels at fixed
\(k,\kappa,\rho,\sigma,\gamma\). The following lower bound matches this
dependence on \(d\) and \(\epsilon\) for estimators with exact knowledge
of the input distribution.

\begin{theorem}[Minimax label lower bound]\label{thm:minimax}
Assume Gaussian noise \(N(0,\sigma^2)\) with \(\sigma>0\), let
\(d\geq34\), and let \(0<\epsilon\leq(1-\lambda)/32\). Consider any
estimator \(\widehat f\) that is a measurable function of \(n\) labeled
samples, any number of independent unlabeled samples, independent
randomness, and the exact values of \(k,\kappa,\rho,v\), and \(\sigma\). If
\[
 n\leq\frac{\sigma^2(d-2)\log2}{1024\,\epsilon},
\]
then
\(\sup_{w\in\Sph^{D-1}}\Prob_w\{\risk_w(\widehat f)\geq\epsilon\}\geq1/2\).
Consequently, a procedure with
\(\sup_w\Prob_w\{\risk_w(\widehat f)\geq\epsilon\}\leq\gamma<1/2\) needs more
than \(\sigma^2(d-2)\log2/(1024\epsilon)\) labels; so does any procedure
with \(\sup_w\Prob_w\{\risk_w(\widehat f)>\epsilon'\}\leq\gamma\) for some
\(\epsilon'<\epsilon\). Also,
\(\sup_w\E\risk_w(\widehat f)\geq\epsilon/2\) in the stated regime.
\end{theorem}

\begin{proof}[Proof outline]
Embed a Varshamov--Gilbert hypercube code in a spherical cap of radius
\(s=4\sqrt{\epsilon/(k(1-\lambda))}\) around a fixed direction. The Gram
identity of Appendix~\ref{app:spectrum} converts hidden-direction
separation into \(L^2(P_X)\) separation, with two-sided constants
\(k(1-\lambda)/2\) and \(k(1-\lambda)\) per unit squared distance. The
Kullback--Leibler divergence between two labeled samples is
\(n\norm{f_w-f_{w'}}^2/(2\sigma^2)\). Unlabeled data and the known
parameters are independent of \(w\), so they do not change the mutual
information. Fano's inequality concludes the proof
(Appendix~\ref{app:minimax}).
\end{proof}

Together with Proposition~\ref{prop:mean} and Theorem~\ref{thm:upper}, the
labeled sample complexity of this model is \(\Theta(d/\epsilon)\) in
\((d,\epsilon)\) at fixed \(k,\kappa,\rho\), \(\sigma>0\), and confidence.
The rate is achieved by the moment learner and is unimprovable by any
procedure. No label-independent span of rank \(o(d^k)\) achieves it. The
lower bound requires \(\sigma>0\); the noiseless case and the optimal
dependence on \((k,\kappa,\rho)\) remain open.

\section{A separation under a common success criterion}\label{sec:separation}

\begin{theorem}[Non-asymptotic labeled-sample separation]\label{thm:separation}
Fix \(k\geq2\), \(\kappa>0\), \(0<\rho<1\), and finite \(\sigma^2\).
Let \(\lambda\) be~\eqref{eq:lambda},
\(\beta=(1-\lambda)^k>0\),
\(\epsilon_0=\beta/8\), \(\gamma_0=\beta/16\), and
\(d_0=\max\{4,k(k-1)+1\}\). For every \(d\geq d_0\):
\begin{enumerate}
\item Algorithm~\ref{alg:moment} with \(\gamma=\gamma_0\) and the budgets
\eqref{eq:explicit-budgets} at \(\epsilon=\epsilon_0\) satisfies
\(\Prob\{\risk_w(\widehat f)>\epsilon_0\}\leq\gamma_0\)
for every fixed \(w\). Both budgets are affine in \(d\), with coefficients
depending only on \(k,\kappa,\rho,\sigma^2\).
\item Every label-independent span procedure of rank
\(M\leq N_{d-1,k}/2\) has some fixed \(w\) for which
\(\Prob\{\risk_w(\widehat f)>\epsilon_0\}>\gamma_0\).
This holds even with exact input-distribution knowledge and unlimited
unlabeled data, and it extends to label-based selection among \(J\) spans
whenever \(JM\leq N_{d-1,k}/2\).
\end{enumerate}
Since \(N_{d-1,k}\geq(d-1)(d-2)^{k-1}/k!\), an input-aware KRR predictor
using one fixed kernel needs more than \((d-1)(d-2)^{k-1}/(2\,k!)\) training
sections to meet the same uniform success criterion. Random features require
the corresponding width, not necessarily that many labels when an
arbitrarily large feature space and a different readout procedure are
allowed.
\end{theorem}

\begin{proof}
The upper statement is Corollary~\ref{cor:budgets} with fixed
\(\epsilon_0,\gamma_0\); it holds at every \(d\geq4\).
For the lower statement, \(D=d-1\geq k(k-1)\), so~\eqref{eq:top-weight}
gives \(N_{D,k}\eta_k\geq\beta/2\).
For \(M\leq N_{D,k}/2\),~\eqref{eq:top-harmonic} gives
\(L_M\geq\beta/4\). By~\eqref{eq:failure-lower},
the average failure probability is at least
\[
 \frac{\beta/4-\beta/8}{1-\beta/8}
 \geq\beta/8>\gamma_0 .
\]
It is therefore at least this large for some fixed direction.
Corollary~\ref{cor:pooled} gives the pooled statement. Finally,
\(k!N_{D,k}=(D+2k-2)\prod_{i=1}^{k-1}(D+i-2)\geq D(D-1)^{k-1}\).
\end{proof}

Table~\ref{tab:criteria} in Appendix~\ref{app:numerics} evaluates the
theorem's criterion \((\epsilon_0,\gamma_0)\) next to the empirical
criterion \((\epsilon,\delta)=(0.1,0.1)\) used below. At \(\kappa=2\) and
\(\rho=0.4\), \((\epsilon_0,\gamma_0)=(0.051,0.025)\) for \(k=2\) and
\((0.032,0.016)\) for \(k=3\). The theorem's criterion is stricter for
these parameters, so its necessary ranks are larger: at \(d=512\), \(107{,}166\)
versus \(69{,}831\) for \(k=2\), and \(18{,}326{,}789\) versus
\(5{,}910{,}910\) for \(k=3\). Under Gaussian noise,
Proposition~\ref{prop:mean-hp} shows that Part~1 of
Theorem~\ref{thm:separation} holds identically for the plain-mean learner
(Algorithm~\ref{alg:moment}\('\)) with linear-in-\(d\) budgets and polylogarithmic
confidence dependence.

\section{General unknown links and a one-step neural gradient bridge}\label{sec:extensions}

We extend the spectrum and moment analysis from the known Hermite target
\(f_w(x)=h_k(a_w^\top x)\) to unknown general \(L^2\) links. We then
relate the supervised moment to a single preconditioned ReLU gradient step.

\subsection{Exact spectrum and unknown-link recovery for general \texorpdfstring{\(L^2\)}{L2} links}

Let \(g\in L^2(\mathcal N(0,1))\) have Hermite expansion
\(g(z)=\sum_{m=0}^\infty c_m h_m(z)\) with
\(\norm{g}_{L^2}^2=\sum_{m=0}^\infty c_m^2<\infty\), and consider the
general single-index target \(f_w(x)=g(a_w^\top x)\) under the same spiked
Gaussian covariate model~\eqref{eq:model}. Denote by \(\eta_{m,j}\) the
degree-\(j\) eigenvalue~\eqref{eq:eigenvalues} of Theorem~\ref{thm:spectrum}
for the pure degree-\(m\) target (with \(\eta_{0,0}=1\) and
\(\eta_{m,j}=0\) for \(j>m\)).

\begin{theorem}[Exact target spectrum for general \(L^2\) links]\label{thm:general-link}
The nonzero eigenvalues of \(T_g=\E_W[f_W\otimes f_W]\) on \(L^2(P_X)\) are
the positive values of
\begin{equation}\label{eq:general-eigenvalues}
 \eta_j(g)=\sum_{m=j}^\infty c_m^2\eta_{m,j},\qquad j\geq0,
\end{equation}
each with multiplicity \(N_{D,j}\) (adding multiplicities when values
coincide), satisfying \(\sum_{j=0}^\infty N_{D,j}\eta_j(g)=\norm{g}_{L^2}^2\).
Letting \(\nu_1(g)\geq\nu_2(g)\geq\cdots\geq0\) be their decreasing
rearrangement, every label-independent rank-\(M\) span obeys
\begin{equation}\label{eq:general-rank-bound}
 \E_{W,\mathrm{data}}\risk_W(\widehat f)
 \geq L_M(g):=\norm{g}_{L^2}^2-\sum_{\ell=1}^M\nu_\ell(g),
 \qquad
 \Prob\{\risk_W(\widehat f)>\epsilon\}
 \geq\left(\frac{L_M(g)-\epsilon}{\norm{g}_{L^2}^2-\epsilon}\right)_+ .
\end{equation}
In particular, for every degree \(k\geq1\) with \(c_k\neq0\),
\(L_M(g)\geq c_k^2\eta_{k,k}(N_{D,k}-M)_+\), so every permissible span
of rank \(M\leq N_{D,k}/2\) incurs average risk at least
\(\tfrac14 c_k^2(1-\lambda)^k\) whenever \(d\geq\max\{4,k(k-1)+1\}\).
\end{theorem}

Although the operator \(T_g\) couples distinct Hermite chaoses through cross terms
\(c_m c_{m'} h_m\otimes h_{m'}\), Hilbert--Schmidt duality with the zonal
Gram kernel \(K_g(w,w')=\sum_{m\ge0}c_m^2[\lambda+(1-\lambda)\ip{w}{w'}]^m\)
diagonalizes \(T_g\) exactly (Appendix~\ref{app:extensions}). We verify
\eqref{eq:general-eigenvalues} in exact rational arithmetic on the mixed
chaos \(\mathcal H_2\oplus\mathcal H_3\) in \texttt{spectrum\_exact.py}.

For centered links of information exponent \(k\), higher Hermite modes
contribute zero to the supervised moment~\eqref{eq:moment-identity}.
After estimating the index, fitting the unknown link requires
\(O(1/\epsilon)\) labels independent of \(d\).

\begin{proposition}[Zero-interference recovery for unknown general links]\label{prop:unknown-link}
Let \(Y=g(a_w^\top X)+\xi\) where \(g=\sum_{m=k}^\infty c_mh_m\in L^2(\mathcal N(0,1))\)
has information exponent \(k\geq2\) (\(c_0=\cdots=c_{k-1}=0\), \(c_k\neq0\)),
and independent noise \(\xi\) has mean zero and variance at most \(\sigma^2\).
\begin{enumerate}
\item \textbf{Zero higher-mode interference.} For every deterministic unit
\(h\),
\begin{equation}\label{eq:general-moment}
 \E[Y(h^\top X)^{k-1}X]=c_k\sqrt{k!}\,(h^\top\Sigma a_w)^{k-1}\Sigma a_w .
\end{equation}
No smoothness or polynomial assumption on \(g\) is required; all higher
Hermite modes \(m>k\) cancel identically.
\item \textbf{Unknown-link prediction in \(O(d/\epsilon)\) labels.}
Assume \(\E g(G)^6\leq M_6<\infty\) and truncation tail
\(\sum_{m>L}c_m^2\leq\epsilon_{\rm tail}\). Run Algorithm~\ref{alg:moment} (or~\ref{alg:moment}\('\)) on
\((n_u,n_1)\) samples at degree \(k\) to obtain \(\widehat a\) with
\(\norm{\Sigma^{1/2}\widehat a-s a}\leq\delta_a\), where
\(s=\operatorname{sign}(c_k(\widehat v^\top\Sigma a_w)^{k-1})\),
and \(\norm{\Sigma^{1/2}\widehat a}\leq2\). On an independent split of
\(n_2\) labeled samples, set
\(\widehat c_m=n_2^{-1}\sum_{i=1}^{n_2}Y'_i h_m(\widehat a^\top X'_i)\)
(\(0\leq m\leq L\)) and \(\widehat f(x)=\sum_{m=0}^L\widehat c_m h_m(\widehat a^\top x)\).
Then, conditional on \(\widehat a\),
\begin{align}\label{eq:unknown-link-risk}
 \E\big[\risk_w(\widehat f)\mid\widehat a\big]
 &\leq 3\epsilon_{\rm tail}
 +3\delta_a^2\left(\sum_{m=0}^L|c_m|L_m+\norm{g}_{L^2}\sum_{m=0}^L H_m L_m\right)^2 \notag\\
 &\quad+\frac{3(M_6^{2/3}+\sigma^2)}{n_2}\left(\sum_{m=0}^L H_m^2\right)^2 .
\end{align}
Consequently, choosing \(n_1=O_{k,L,\kappa,\rho,\sigma,c_k,M_6}(d/\epsilon)\)
and \(n_2=O_{L,\sigma,M_6}(1/\epsilon)\) (dimension-independent) achieves
risk \(O(\epsilon+\epsilon_{\rm tail})\) without knowing \(g\).
\end{enumerate}
\end{proposition}

\subsection{One-step preconditioned ReLU gradient bridge}

To connect the PCA--moment mechanism to gradient-based neural feature
learning \citep{ba2022high,damian2022neural,mousavi2023structured},
consider a symmetrically initialized two-layer ReLU neuron
\(\phi_b(z)=\max(0,z+b)\) (so the initial network output is zero) whose
first-layer weight is initialized from the unlabeled PCA direction as
\(w_0=\widehat v/\sqrt{\widehat v^\top\widehat\Sigma\widehat v}\). On an
independent labeled batch of size \(n_1\), the empirical first-layer
squared-loss gradient is
\(\widehat g_\phi(b)=n_1^{-1}\sum_{i=1}^{n_1}Y_i\mathbf 1\{w_0^\top X_i+b>0\}X_i\),
and a single preconditioned (whitened) gradient step produces
\(w_1=\widehat\Sigma^{-1}\widehat g_\phi(b)\).

\begin{proposition}[One-step preconditioned ReLU feature extraction]\label{prop:one-step-relu}
Let \(Y=h_k(a_w^\top X)+\xi\) with \(k\geq2\) and independent mean-zero
noise of variance at most \(\sigma^2\). Conditional on the unlabeled split,
put \(\tau_0=\sqrt{w_0^\top\Sigma w_0}\), \(q_0=(w_0/\tau_0)^\top\Sigma a_w\),
\(z_0=-b/\tau_0\), and \(\varphi(z)=(2\pi)^{-1/2}e^{-z^2/2}\).
\begin{enumerate}
\item \textbf{Exact Stein identity.} The population first-layer ReLU
gradient satisfies
\begin{equation}\label{eq:relu-stein}
 \E\big[Y\mathbf 1\{w_0^\top X+b>0\}X\mid\mathcal F_u\big]
 =\Sigma\big(A_\phi(b)\,a_w+B_\phi(b)\,w_0\big),
\end{equation}
where
\[
 A_\phi(b)=\sqrt{\frac{k}{k-1}}\,\varphi(z_0)h_{k-2}(z_0)\,q_0^{k-1},\qquad
 B_\phi(b)=\frac{\varphi(z_0)}{\tau_0}\,h_k(z_0)\,q_0^k .
\]
In particular, \(A_\phi(0)=(2\pi)^{-1/2}\sqrt2\,q_0\neq0\) for \(k=2\)
at zero bias, whereas for \(k=3\) zero bias gives \(A_\phi(0)=0\) and any
nonzero bias \(b\neq0\) yields
\(A_\phi(b)=-\sqrt{3/2}\,\varphi(z_0)(b/\tau_0)q_0^2\neq0\).
\item \textbf{Exact hidden-direction extraction via \(\widehat\Sigma\)-orthogonalization.}
Let \(z_\perp=w_1-(w_0^\top\widehat\Sigma w_1)w_0\) be the
\(\widehat\Sigma\)-orthogonalized one-step update and
\(\widehat w_\perp=z_\perp/\sqrt{z_\perp^\top\widehat\Sigma z_\perp}\).
In population, the \(\Sigma\)-orthogonalization cancels \(B_\phi(b)w_0\)
identically, leaving \(z_\perp^\star=A_\phi(b)(a_w-(q_0/\tau_0)w_0)\) with
\(a_w\in\spanof\{w_0,z_\perp^\star\}\). Moreover, because the ReLU
derivative is bounded in \([0,1]\), the score variance satisfies
\(\E\norm{Y\mathbf 1\{w_0^\top X+b>0\}X}^2\leq(1+\kappa)d(\sqrt3\norm{h_k}_{L^4}^2+\sigma^2)\)
without the \((k-1)\)th Gaussian moment growth of~\eqref{eq:Vk}. Under
the unlabeled covariance event of Lemma~\ref{lem:covariance} with
\(e\leq\min\{\kappa\rho/8,1/8\}\), whenever \(A_\phi(b)\neq0\),
\(n_1=O_{k,\kappa,\rho,\sigma,b}(d/\epsilon)\) labels suffice to recover
\(a_w\) inside the two-dimensional learned subspace
\(\spanof\{w_0,\widehat w_\perp\}\) to squared whitened projection error
at most \(\epsilon\).
\end{enumerate}
\end{proposition}

\begin{figure}[t]
\centering
\includegraphics[width=\linewidth]{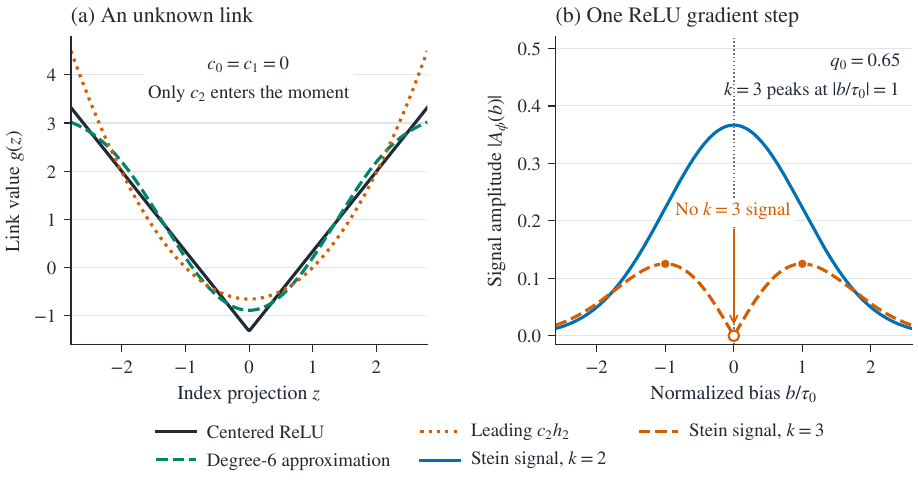}
\caption{The lowest Hermite mode determines the supervised moment, while the
ReLU-gradient signal depends on bias. (a) Unit-normalized centered ReLU,
its degree-6 Hermite approximation, and the leading term \(c_2h_2\).
Higher modes contribute zero to \(\E[Y(\widehat v^\top X)X]\); the
finite-degree approximation retains a truncation error.
(b) Exact Stein signal \(|A_\phi(b)|\) at \(q_0=0.65\): \(k=2\) peaks at
zero bias, and \(k=3\) has zero signal there and peaks at
\(|b/\tau_0|=1\).}
\label{fig:extensions-bridge}
\end{figure}

Proposition~\ref{prop:one-step-relu}, proved in Appendix~\ref{app:extensions},
gives the bias conditions for feature extraction: \(k=3\) requires
\(b\neq0\), whereas \(k=2\) succeeds at \(b=0\). Preconditioning aligns
a single ReLU gradient step with the
hidden direction \(w\perp v\) at the same \(O(d/\epsilon)\) sample rate
as the supervised moment estimator. Figure~\ref{fig:extensions-bridge}
shows zero higher-mode interference for
centered ReLU and the exact Stein signal amplitude \(|A_\phi(b)|\) across
biases for \(k\in\{2,3\}\).

\section{Numerical experiments}\label{sec:experiments}

\paragraph{Design and success criterion.}
We evaluate the model in~\eqref{eq:model} with degrees \(k=2,3\),
independent unlabeled and labeled Gaussian samples, and random spike
and hidden directions in each trial. Unless varied explicitly,
\(\kappa=2\), \(\rho=0.4\), \(\sigma=0.5\), and \(n_u=n\).
Algorithm~\ref{alg:moment} uses \(\gamma=0.05\), giving 31 blocks;
Algorithm~\ref{alg:moment}\('\) replaces the block medoid by the ordinary
sample mean of the same supervised moment. For the empirical comparison
we call a trial successful when its regression-function risk is at most
\(\epsilon=0.1\), and locate the smallest tested \(n\) at which the
observed failure fraction is at most \(\delta=0.1\). We interpolate
that first crossing on the log-sample scale and denote it by
\(n^\star\); a missing crossing means the
threshold was not reached on the tested grid. This finite-trial
criterion is common to the methods below but differs numerically from
the \((\epsilon_0,\gamma_0)\) of Theorem~\ref{thm:separation}; see
Table~\ref{tab:criteria}.

The moment learner's risk is calculated by Gaussian quadrature, which
is exact for the relevant polynomial up to floating-point error.
Moment-scaling and ablation cells use 64 independent trials; phase and
unlabeled-budget cells use 32. The KRR comparisons use eight trials per
cell and an independent test set of 8192 covariates per trial. We fit
four kernels: a raw and an empirically whitened two-layer ReLU NTK,
an empirically whitened polynomial kernel, and an oracle
spike-aware polynomial kernel. Each uses exact leave-one-out ridge
selection from the same 19-value grid. The oracle kernel knows the
spike and covariance, but no labels or hidden direction when its span
is constructed. Each of the four predictors remains in the span of its
own \(n\) training sections, so each individually faces the rank-\(n\)
obstruction. We report the minimum of their four thresholds only as a
descriptive summary. A procedure that used labels to select among the
four kernels would be a different, deployable procedure facing the
pooled rank-\(4n\) obstruction of Corollary~\ref{cor:pooled}. We plot both
reference lines. A two-layer ReLU network trained with AdamW is also
reported as a descriptive comparator; it is outside the theorems.

\paragraph{Reproducibility.}
The numerical study comprises 764 GPU units in total: a 620-unit core suite
run on one NVIDIA RTX 4090 (repository revision \texttt{4464a6d}, launched
via \path{bash theory/run_project_gpu.sh p1 0}) and a 144-unit companion
extension suite (\path{experiments/run_extensions.py}) run on two NVIDIA
RTX 4090 GPUs. Each unit records its configuration, source digest, random
seed, environment, and per-trial output under \path{results/}; the analysis
scripts generate the JSON summaries. The supplementary archive contains
\path{paper/experiment_data/summary.json} (SHA-256
\texttt{7429a240\ldots 6c5c9a}), with per-dimension learning curves, failure
fractions, and 500 bootstrap replicates of every threshold, together with
\path{revision_numerics.json} recording the derived numerical summaries.
\path{paper/make_paper_figures.py} and \path{paper/make_revision_tables.py}
regenerate all figures and tables from these files. The exact-spectrum check
and the asymptotic formulas are implemented in \path{spectrum_exact.py} and
\path{asymptotics.py} and covered by the test suite.

\paragraph{Sample thresholds and the rank obstruction.}
For this empirical criterion, define the necessary representation rank
\[
 M_{\min}(d,k)=\min\{M:L_M\leq\epsilon+(1-\epsilon)\delta\}.
\]
Corollary~\ref{cor:failure} rules out uniform success by every
label-independent span of rank smaller than \(M_{\min}\). This rank is necessary for representing the target; the sample complexity
of an individual kernel also depends on its estimator. Its log--log slope over the displayed dimensions is 1.96 for
\(k=2\) and 2.93 for \(k=3\). The corresponding slopes of the measured
\(n^\star(d)\) for Algorithm~\ref{alg:moment} are 1.07 and 1.09
(Table~\ref{tab:thresholds}). The 95\% intervals resample the 64 trial
indices jointly along each nested learning curve, with 500 bootstrap
replicates. These intervals describe uncertainty conditional on the tested grid and
simulation design.
The plain-mean slopes below one reflect finite-\(d\) fluctuations of the
\(0.9\)-quantile criterion around the deterministic limit of
Theorem~\ref{thm:limit}, which has slope exactly one.

\begin{table}[t]
\centering
\footnotesize
\setlength{\tabcolsep}{4pt}
\begin{tabular}{clccc}
\toprule
\(k\) & Moment aggregation & slope of \(n^\star(d)\) (95\% bootstrap) & first tested crossover & \(n^\star(512)\) \\
\midrule
2 & block medoid (Algorithm~\ref{alg:moment}) & 1.07 [1.01, 1.12] & none & \(1.28\times10^6\) \\
2 & plain mean (Algorithm~\ref{alg:moment}\('\)) & 0.91 [0.89, 0.97] & 512 & \(6.11\times10^4\) \\
3 & block medoid (Algorithm~\ref{alg:moment}) & 1.09 [1.06, 1.14] & none & \(1.57\times10^7\) \\
3 & plain mean (Algorithm~\ref{alg:moment}\('\)) & 0.88 [0.84, 0.95] & 256 & \(4.94\times10^5\) \\
\bottomrule
\end{tabular}
\caption{Finite-grid label thresholds at risk \(\epsilon=0.1\) and observed
failure fraction \(\delta=0.1\). The crossover is the first tested
dimension with \(n^\star<M_{\min}\), and ``none'' means no crossing
through \(d=512\). Table~\ref{tab:crossover} certifies the two plain-mean
crossings at grid points without interpolation.}
\label{tab:thresholds}
\end{table}

\begin{figure}[t]
\centering
\includegraphics[width=\linewidth]{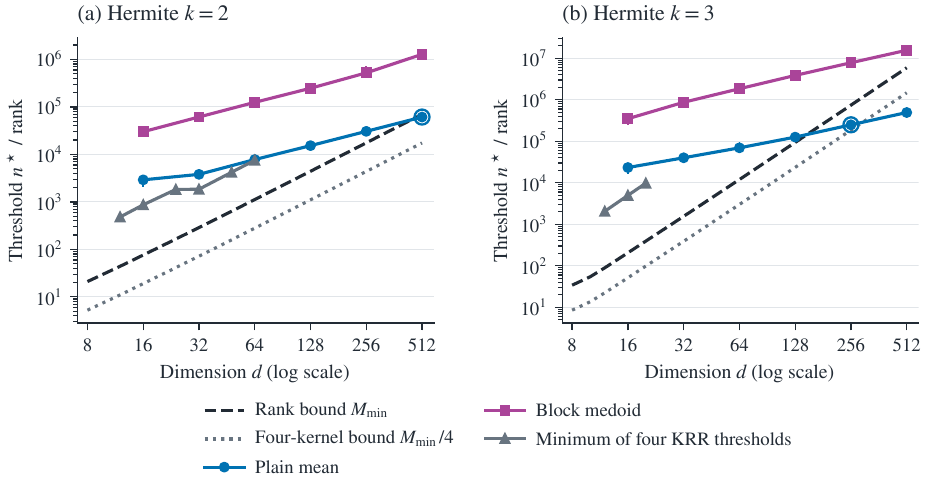}
\caption{Plain averaging crosses the necessary rank bound on the tested grid,
while the block medoid stays above it through \(d=512\).
Dashed lines show \(M_{\min}\), and dotted lines show \(M_{\min}/4\) for
label-based selection among four kernels (Corollary~\ref{cor:pooled}).
Triangle markers show the minimum of four separately measured KRR
thresholds; each individual KRR procedure faces the dashed bound.
Moment thresholds use 64 trials, with vertical 95\% intervals from 500
joint-bootstrap replicates; open rings highlight the first tested plain-mean
crossings below \(M_{\min}\). Both axes use logarithmic scales.}
\label{fig:separation}
\end{figure}

The block medoid stays above the rank obstruction through \(d=512\)
(Figure~\ref{fig:separation}): at that dimension it
uses about \(1.28\times10^6\) labels for \(k=2\), versus
\(M_{\min}=69{,}831\), and \(1.57\times10^7\) for \(k=3\), versus
\(M_{\min}=5{,}910{,}910\). The plain mean crosses at the first tested
dimensions \(d=512\) and \(d=256\), respectively. At the largest tested grid point below \(M_{\min}\)
(\(n=65{,}536\) for \(k=2,d=512\); \(n=524{,}288\) for \(k=3,d=256\)), all 64
trials succeeded. The one-sided 95\% Clopper--Pearson bound on the failure
probability there is \(0.046<\delta\) (Table~\ref{tab:crossover}). The
bootstrap distribution of \(n^\star/M_{\min}\) is degenerate for \(k=2\)
because the failure fraction jumps from one to zero between adjacent grid
points; the tested-grid failure count provides the confidence bound. Against
the pooled four-kernel line, the plain mean crosses for \(k=3\) at
\(d=512\) but not for \(k=2\). At smaller dimensions, tuned KRR often needs
fewer labels: for \(k=2,d=64\), the minimum measured KRR threshold is about
\(7.52\times10^3\), the plain mean's is \(7.79\times10^3\), and
Algorithm~\ref{alg:moment}'s is \(1.25\times10^5\). The measured KRR curves extend through \(d=64\) for \(k=2\) and \(d=32\)
for \(k=3\).

\begin{figure}[t]
\centering
\includegraphics[width=\linewidth]{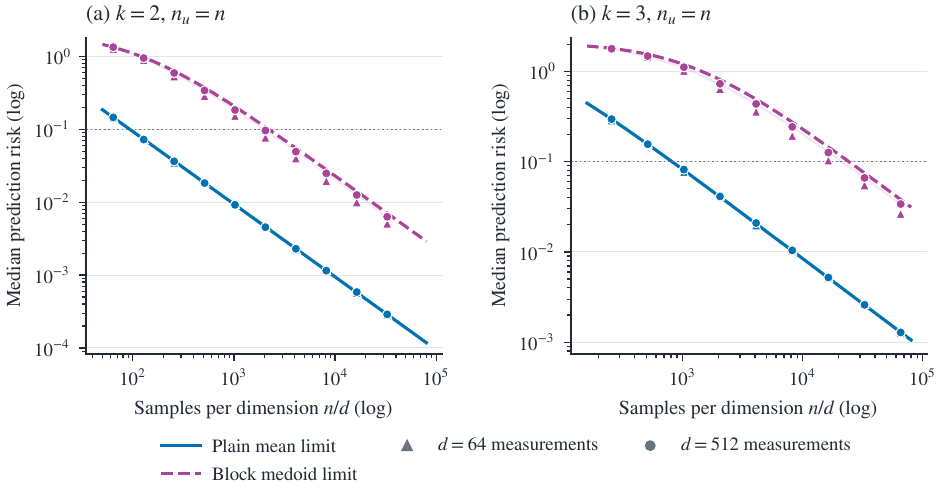}
\caption{The proportional risk limit closely matches the measured plain-mean
learning curves. Lines show \(R_\infty(c/B,c)\) from
Theorem~\ref{thm:limit}, with \(B=1\) for the plain mean and \(B=31\)
for the block medoid at \(n_u=n\). Triangles and circles show medians
from 64 trials at \(d=64\) and \(d=512\), respectively; shading shows
the middle 50\% of trials at \(d=512\). Both axes use logarithmic scales.}
\label{fig:limit}
\end{figure}

\paragraph{Comparison with the proportional risk limit.}
Figure~\ref{fig:limit} compares the measured median risk of both
aggregates with \(R_\infty\) from~\eqref{eq:limit-risk}, evaluated at
\(c=c_u=n/d\) without any fitted parameter. For the plain mean, the
ratio of measured to limiting median risk lies in \([0.990,1.002]\) for
\(k=2\) and \([1.001,1.018]\) for \(k=3\) at \(d=512\), across every
tested label budget with risk between \(0.005\) and \(0.3\)
(Table~\ref{tab:asymptotic}). For the block medoid, the limit is an upper
envelope. The measured ratio rises from about \(0.72\) at \(d=64\) to about
\(0.89\) at \(d=512\), consistent with a finite-dimensional selection gain
that vanishes in the limit (Corollary~\ref{cor:price}). The measured medoid
to plain-mean threshold ratio at \(d=512\) is \(31.7\) for \(k=3\), against
the limiting \(B=31\). The limit predicts the block medoid's crossover with the rank obstruction
under the empirical criterion. The
predicted crossings are \(d\approx745\) for \(k=3\) and
\(d\approx8{,}400\) for \(k=2\). For the plain mean, the predicted
crossings are \(d\approx139\) and \(d\approx352\), and both are consistent
with the first observed crossings on the dyadic grid. These extrapolations use the asymptotic risk formula.

\paragraph{KRR floor and risk-limit checks.}
Across the 356 KRR units, mean test risk stays within three estimated
standard errors of the exact floor \(L_n\) or above it. This implementation
check is subject to test-set error, variation across eight trials per unit,
and multiplicity across the grid. The floor follows from
Theorem~\ref{thm:spectrum} and the exact verification in
Appendix~\ref{app:exact}. The simulations test the proportional risk
formula of Theorem~\ref{thm:limit}; the conservative sufficient conditions
of Theorem~\ref{thm:upper} exceed the tested budgets.

\paragraph{Computation.}
Table~\ref{tab:runtime} reports CPU wall-clock time and peak traced memory
at \(k=2,d=32\), a setting where all methods are feasible. At
\(n=n_u=8{,}192\), Algorithm~\ref{alg:moment} takes about \(4\) ms and
\(2.5\) MiB. The raw-NTK KRR with exact LOO over 19 penalties takes about
\(46\) s and \(3.5\) GiB, dominated by the \(n\times n\) kernel and its
eigendecomposition. The moment learner's dense cost is
\(O(n_ud^2+d^3+nd+B^2d)\), against \(O(n^2d+n^3)\) for KRR. These timings compare the implementations at the stated parameters.

\begin{figure}[t]
\centering
\includegraphics[width=\linewidth]{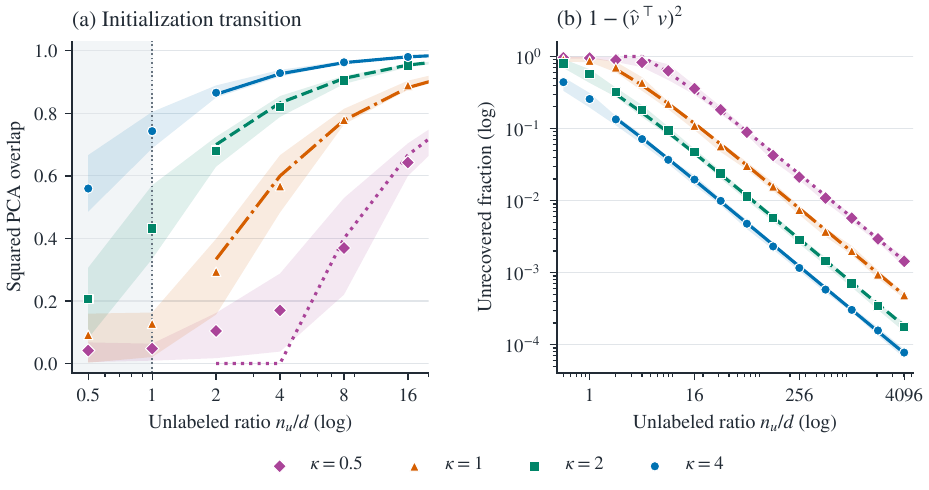}
\caption{Stronger spikes give more accurate PCA initialization at the same
unlabeled budget. At \(d=64,k=3,n=4096d\), points show mean squared
PCA overlap over 32 trials and colored bands show the middle 50\% of
trials. Panel (a) focuses on \(n_u/d\leq16\); panel (b) shows the
unrecovered fraction \(1-(\widehat v^\top v)^2\) across the full budget
range. Reference curves use the proportional spiked-covariance limit of
\citet{paul2007eigenstructure} for \(n_u/d>1\); the gray region in (a)
marks singular empirical covariance. The horizontal axes and the vertical
axis in (b) use logarithmic scales.}
\label{fig:pca}
\end{figure}

\paragraph{Unlabeled data and ablations.}
At \(d=64,k=3\) with \(n=4096d\), the mean squared overlap of the
sample top eigenvector with the spike follows the proportional
spiked-covariance formula as \(n_u/d\) grows
\citep{paul2007eigenstructure}; Figure~\ref{fig:pca} shows the finite
sample deviations at small \(n_u/d\). At \(n_u<d\), the empirical
covariance is singular and Algorithm~\ref{alg:moment} declares failure
while a top eigenvector remains defined. A useful PCA direction can
therefore coexist with unstable covariance inversion.

At \(d=32,k=3\), replacing the block medoid by a plain mean reduces
the measured threshold from about \(8.08\times10^5\) to
\(4.21\times10^4\) labels under Gaussian noise, and from
\(8.08\times10^5\) to \(3.76\times10^4\) under the scaled
finite-variance Student-\(t_3\) noise. Removing covariance correction
or using a random initializer does not reach the criterion by the
largest tested budget of \(1{,}048{,}576\) labels. These observations
separate the contributions of initialization and covariance correction
from the aggregation constant. The measured medoid-to-mean threshold ratio
of about \(19\) at this small dimension is below the limiting factor
\(B=31\) of Corollary~\ref{cor:price}, as expected from the
finite-dimensional selection gain. Proposition~\ref{prop:mean} covers the
plain mean under both noise laws, since it only requires finite variance.
Theorem~\ref{thm:limit} assumes a finite fourth moment, so it covers the
Gaussian case but not Student-\(t_3\) noise.

The two-layer ReLU network in the original 620-unit suite reaches median
risk 0.064 at \(k=2,d=64\) with 16,384 labels across four trials, after
selecting weight decay and early stopping on a held-out part of those
labels. We also ran a separate 144-unit study of the theoretical extensions on two
NVIDIA RTX 4090 GPUs (\texttt{run\_extensions.py}). All 144 units completed
in 13.6 minutes.

\subsection{Experiments on the theoretical extensions}\label{sec:gpu-extensions}

The 144-unit companion suite tests four grids independently of the
original 620-unit archive: (i) multi-seed two-layer ReLU scaling and
one-step preconditioned ReLU (\texttt{nn\_scaling}, 55 units, \(d\in\{16,32,64,128,256\}\),
\(k\in\{2,3\}\), 10 trials for packed 3-decay AdamW with width 1024, max
3000 steps, and early stopping; 16 trials for one-step ReLU), (ii) a
\(k=3\) bias ablation at \(d=64\) (5 units, 16 trials, \(b\in\{0,0.5,1,1.5\}\)),
(iii) a 44-configuration structured-versus-empirical covariance sweep
(32 trials, \(d\in\{256,512\}\), \(n/d=1000\), \(n_u/d\in[0.35,16]\),
\(\kappa\in\{2,8,32\}\)), and (iv) unknown non-Hermite links
(\texttt{unknown\_link}, 40 units, \(d\in\{32,64,128,256\}\), 16 trials
for unknown-link moments and 10 trials for PCA-whitened ReLU on
unit-normalized centered ReLU and mixed polynomial
\(g\propto 0.6h_2-0.5h_3+0.4h_4\)).

\begin{figure}[t]
\centering
\includegraphics[width=\linewidth]{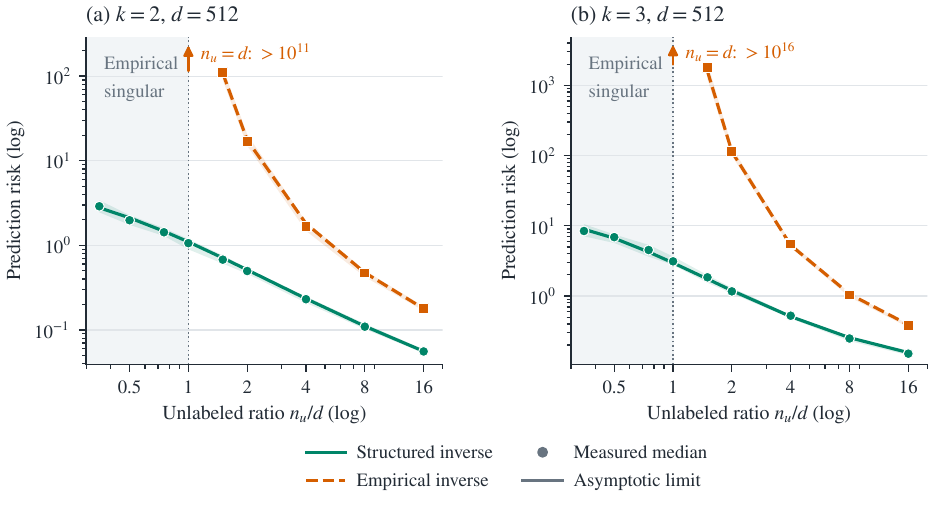}
\caption{Structured covariance correction stays finite below the empirical
inversion threshold. Panels show \(k=2\) and \(k=3\) at
\(d=512,\kappa=2,n/d=1000\), with points for 32-trial medians and curves
for Theorems~\ref{thm:structured-limit} and~\ref{thm:limit}.
Bands show the middle 50\% of trials; the gray region marks
\(n_u<d\), where empirical inversion is singular.
Upward arrows mark off-scale empirical risks at \(n_u=d\).
For \(k=2\), structured correction reduces risk by
\(3.3\times\text{--}34\times\) at \(n_u/d\in[2,16]\); both axes use
logarithmic scales.}
\label{fig:ext-structured}
\end{figure}

\paragraph{Structured versus empirical covariance below \(n_u=d\).}
Across all 44 configurations in the structured-covariance sweep, the
parameter-free asymptotic formula of
Theorem~\ref{thm:structured-limit} matches the measured structured median
risk to a median relative difference of \(2.9\%\) (maximum \(15.2\%\);
Figure~\ref{fig:ext-structured}). At \(k=2,d=512,\kappa=2\) and
\(n/d=1000\), measured structured median risk is \(0.4973\) (predicted
\(0.5136\)) versus \(17.03\) for the empirical inverse at \(n_u/d=2\),
\(0.1094\) (predicted \(0.1109\)) versus \(0.4709\) at \(n_u/d=8\), and
\(0.0558\) (predicted \(0.0560\)) versus \(0.1816\) at \(n_u/d=16\).
Below the singular boundary (\(n_u/d\in\{0.35,0.5,0.75\}\)), all 448
empirical-inverse trials across the 14 singular configurations fail with
status \texttt{singular}, whereas the structured estimator remains finite
and close to~\eqref{eq:structured-risk} (e.g., \(1.9797\) measured vs.\
\(2.1151\) predicted at \(n_u/d=0.5,d=512,k=2\)). At \(n_u=d\), the empirical inverse is computable, but its risk is large
(\(>10^{11}\) risk for \(k=2\) and \(>10^{16}\) for \(k=3\)), while the
structured inverse stays at \(1.0616\) (\(k=2\)) and \(3.1157\) (\(k=3\)).

\begin{figure}[t]
\centering
\includegraphics[width=\linewidth]{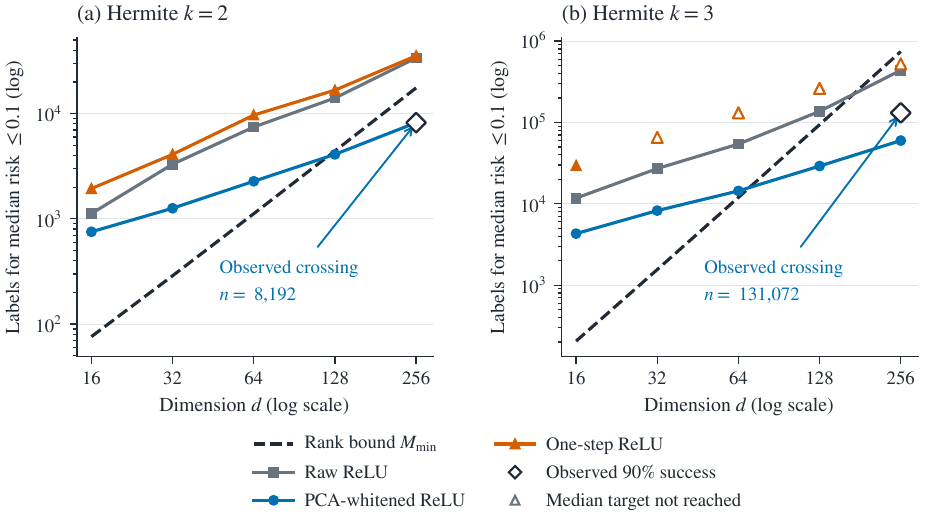}
\caption{PCA-whitened ReLU has lower median-risk label thresholds than raw
ReLU and the one-step estimator on the tested grid.
Lines show interpolated crossings of median risk \(0.1\), using 10
trials for the trained networks and 16 for one-step ReLU, against the
rank bound \(M_{\min}(d,k)\).
Diamonds mark tested PCA-whitened budgets at \(d=256\) with empirical
failure fraction at most \(0.1\): \(8{,}192\) labels for \(k=2\) and
\(131{,}072\) for \(k=3\).
Open triangles mark the largest tested budgets where the
median-risk target was not reached. Both axes use logarithmic scales.}
\label{fig:ext-nn}
\end{figure}

\paragraph{Neural scaling, PCA whitening, and one-step ReLU.}
Figure~\ref{fig:ext-nn} and Table~\ref{tab:ext-crossings} compare raw
random-init two-layer ReLU AdamW, PCA-initialized whitened two-layer ReLU
AdamW, and the one-step preconditioned ReLU estimator of
Proposition~\ref{prop:one-step-relu} against \(M_{\min}(d,k)\).
PCA whitening and initialization reduce the measured label thresholds:
at \(d=256\), PCA-whitened ReLU meets the observed criterion
(\(\text{risk}\leq0.1\) with empirical failure rate \(\leq0.1\)) at
\(8{,}192\) labels for \(k=2\) (\(2.1\times\) below \(M_{\min}=17{,}522\),
\(0/10\) failures, median risk \(0.0735\)) and at \(131{,}072\) labels for
\(k=3\) (\(5.7\times\) below \(M_{\min}=743{,}064\), \(0/10\) failures,
median risk \(0.0717\)), with descriptive log--log median-crossing slopes
\(0.86\) (\(k=2\)) and \(0.94\) (\(k=3\)). Raw ReLU has
descriptive slopes \(1.19\) (\(k=2\)) and \(1.28\) (\(k=3\)) and stays
above \(M_{\min}\) at every tested grid point.

\begin{table}[t]
\centering
\footnotesize
\setlength{\tabcolsep}{4pt}
\begin{tabular}{lrrrrrr}
\toprule
Study & \(d\) & Tested labels \(n\) & Rank bound \(M_{\min}\) & Median risk & Failures & 95\% CP upper \\
\midrule
Hermite \(k=2\) & 128 & 4,096 & 4,412 & 0.0853 & 0/10 & 0.259 \\
Hermite \(k=2\) & 256 & 8,192 & 17,522 & 0.0735 & 0/10 & 0.259 \\
Hermite \(k=3\) & 128 & 65,536 & 93,908 & 0.0643 & 1/10 & 0.394 \\
Hermite \(k=3\) & 256 & 131,072 & 743,064 & 0.0717 & 0/10 & 0.259 \\
Centered ReLU & 256 & 16,384 & 22,719 & 0.0936 & 1/10 & 0.394 \\
\bottomrule
\end{tabular}
\caption{Tested-grid empirical crossings below \(M_{\min}\) for the
PCA-whitened two-layer ReLU network under the observed criterion
(\(\text{risk}\leq0.1\), empirical failure rate \(\leq0.1\)). All entries
are actual tested grid points. With 10 trials, the one-sided
95\% Clopper--Pearson upper bounds are \(0.259\) (\(0/10\)) and \(0.394\)
(\(1/10\)), both above the target population failure probability
\(\leq0.1\). These confidence bounds are pointwise across the grid.}
\label{tab:ext-crossings}
\end{table}

\begin{figure}[t]
\centering
\includegraphics[width=\linewidth]{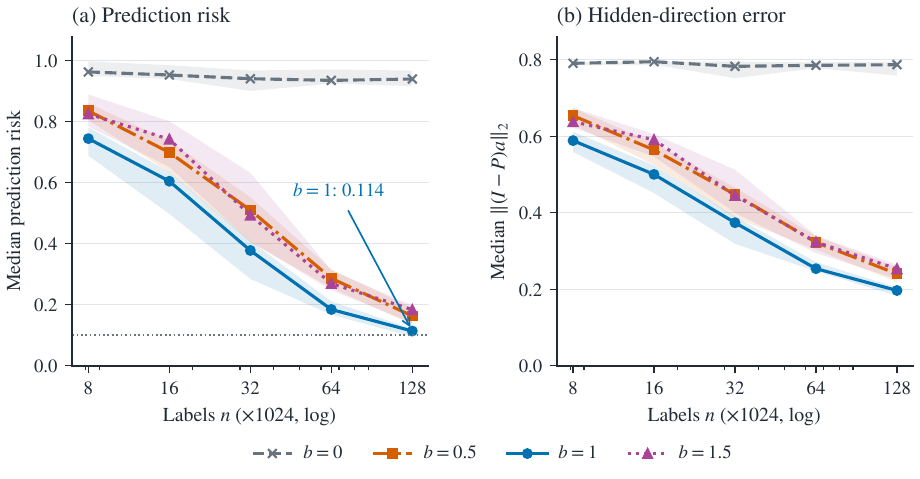}
\caption{Nonzero bias reduces the one-step ReLU risk at \(k=3,d=64\).
Lines and points show medians over 16 trials; bands show the middle 50\%.
At zero bias, \(A_\phi(0)=0\) and risk stays near one. At
\(n=131{,}072\), bias \(b=1\) reduces median risk by \(8.2\times\) to
\(0.1140\) and median whitened subspace error to \(0.197\), consistent
with Proposition~\ref{prop:one-step-relu}. Horizontal axes show labels in
units of 1024 on logarithmic scales; vertical axes are linear.}
\label{fig:ext-bias}
\end{figure}

For \(k=2\), the one-step preconditioned ReLU estimator
(Proposition~\ref{prop:one-step-relu}) scales linearly with dimension
(median-crossing slope \(1.04\), \(n^\star\) slope \(1.01\)), reaching
median risk \(0.0294\) at \(d=256,n=131{,}072\) (matching 3,000-step
PCA-whitened AdamW's \(0.0296\) and outperforming raw AdamW's \(0.0814\)),
while its crossing threshold remains above \(M_{\min}\). For \(k=3\), the
\(d=64\) bias ablation shows the bias dependence predicted by
Proposition~\ref{prop:one-step-relu}
(Figure~\ref{fig:ext-bias}): at \(b=0\) (where \(A_\phi(0)=0\)), median
risk stays flat at \(0.9621\text{--}0.9388\) and subspace error stays at
\(0.79\) across \(n=8{,}192\text{--}131{,}072\), whereas \(b=1.0\) lowers
median risk \(8.2\times\) to \(0.1140\) and subspace error to \(0.1971\)
at \(n=131{,}072\). One-step ReLU does not reach empirical failure rate
\(\leq0.1\) on the
tested \(k=3\) grid
(\(11/16\) failures at \(d=64,n=131{,}072\); median risk \(0.1184\) and
\(16/16\) failures at \(d=256,n=524{,}288\)).

\begin{figure}[t]
\centering
\includegraphics[width=\linewidth]{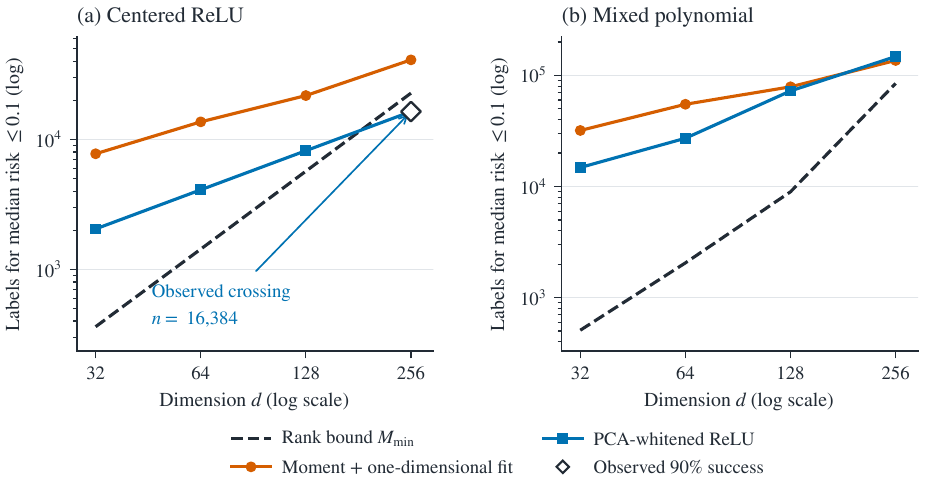}
\caption{PCA-whitened ReLU crosses the general-link rank bound on centered
ReLU at \(d=256\); neither method crosses on the mixed polynomial.
Panels compare centered ReLU and \(g\propto0.6h_2-0.5h_3+0.4h_4\), both
with information exponent \(k=2\). Lines show median-risk thresholds for
the unknown-link moment learner (16 trials) and the trained network
(10 trials), against \(M_{\min}(g)\).
The diamond marks the tested centered-ReLU budget \(n=16{,}384\) with
empirical failure fraction at most \(0.1\). Both axes use logarithmic
scales.}
\label{fig:ext-unknown}
\end{figure}

\paragraph{Unknown non-Hermite links.}
Figure~\ref{fig:ext-unknown} evaluates Theorem~\ref{thm:general-link} and
Proposition~\ref{prop:unknown-link} on two unit-normalized links of
information exponent \(k=2\): centered ReLU (non-polynomial, non-smooth)
and the mixed polynomial \(g\propto 0.6h_2-0.5h_3+0.4h_4\).
Both the unknown-link PCA--moment estimator (with \(L=6\) one-dimensional
Hermite readout on 20\% of the labels) and PCA-whitened ReLU scale
near-linearly in \(d\) while \(M_{\min}(g)\) grows quadratically or faster.
On centered ReLU at \(d=256\), PCA-whitened ReLU meets the observed target
at \(16{,}384\) labels, below \(M_{\min}(g)=22{,}719\) (median risk
\(0.0936\), \(1/10\) failures; Table~\ref{tab:ext-crossings}). The
unknown-link moment estimator reduces median risk below \(0.1\) at every
tested dimension (with median-risk crossing \(n^\star_{\rm med}\) growing from \(7{,}760\) at
\(d=32\) to \(41{,}000\) at \(d=256\) on centered ReLU, and from
\(32{,}000\) to \(136{,}000\) on the mixed polynomial), while staying
above \(M_{\min}(g)\) through \(d=256\); neither method crosses
\(M_{\min}(g)=84{,}725\) on the mixed polynomial within this grid.

\FloatBarrier
\section{Conclusion}\label{sec:conclusion}

For single-index models with rank-one spiked Gaussian covariates, we derived
an exact finite-dimensional rank bound of order \(d^k\) for label-independent
function spans and analyzed a PCA--moment learner under the same success
criterion. The
learner uses linear labeled and unlabeled sample orders, and its
\(\Theta(d/\epsilon)\) label rate is minimax optimal in dimension and
accuracy. Gaussian hypercontractivity gives the plain mean polylogarithmic
confidence dependence, while structured covariance correction avoids the
\((1+\kappa)^2\) factor in the empirical-inverse unlabeled budget. The
proportional risk formulas describe the measured plain-mean and
structured-covariance curves, including \(n_u<d\). The moment identity also
extends to unknown general links and, through Stein's lemma, to one
preconditioned first-layer ReLU gradient step.

The analysis assumes rank-one spiked Gaussian covariates, positive alignment
and spike strength, and independent finite-variance noise; the
hypercontractivity and minimax results require Gaussian noise. Within this
model, unlabeled geometry supplies an initializer, and labels recover the
remaining hidden direction. The synthetic experiments show where the
asymptotic predictions are accurate at finite dimension and where the tested
budgets fall short: one-step ReLU at \(k=3\) does not reach the target
success rate on the current grid. Open problems include the optimal joint
dependence on \((k,\kappa,\rho)\) and the labeled--unlabeled budget split,
multi-step unpreconditioned SGD, adaptation to an unknown information
exponent, and recovery under non-Gaussian or misspecified covariate geometry.

\clearpage
\appendix
\section{Exact target spectrum and the rank bound}\label{app:spectrum}

\subsection{The Gaussian Gram kernel}

If \(U,V\) are standard jointly Gaussian with covariance \(q\), then
\[
 \E\exp(tU-t^2/2)\exp(sV-s^2/2)=\exp(qts).
\]
Comparing coefficients proves
\(\E[h_j(U)h_\ell(V)]={\bf1}_{j=\ell}q^j\).
In the whitened coordinates of~\eqref{eq:lambda},
the two target indices have covariance
\(\lambda+(1-\lambda)\ip{w}{w'}\). Thus
\begin{equation}\label{eq:gram}
 K(w,w')=\ip{f_w}{f_{w'}}_{L^2(P_X)}
       =F(\ip{w}{w'}),\qquad
 F(t)=[\lambda+(1-\lambda)t]^k .
\end{equation}

Let \(\omega_D\) be uniform probability measure on \(\Sph^{D-1}\).
Define \(A:L^2(\omega_D)\to L^2(P_X)\) by
\(A\psi=\int f_w\psi(w)\,d\omega_D(w)\).
The kernel in~\eqref{eq:gram} is square integrable, and \(A\) is Hilbert--Schmidt
with squared norm \(\int\norm{f_w}^2d\omega_D=1\).
The operators \(AA^*=T\) and \(A^*A=K\) have the same nonzero
eigenvalues with multiplicity. For example, a positive-eigenvalue
eigenvector of \(A^*A\) is mapped by \(A\) to a nonzero eigenvector
of \(AA^*\), and conversely by \(A^*\). All targets lie in the finite-dimensional degree-\(k\) Gaussian chaos,
so both operators have finite rank.

\subsection{The normalized spherical integral}

Let \(Q_j\) be the degree-\(j\) Gegenbauer polynomial with parameter
\((D-2)/2\), normalized by \(Q_j(1)=1\). With respect to the
probability measure \(\omega_D\), the addition theorem is
\begin{equation}\label{eq:addition}
 \sum_{r=1}^{N_{D,j}}Y_{j,r}(w)Y_{j,r}(w')
          =N_{D,j}Q_j(\ip{w}{w'}),
\end{equation}
where \(Y_{j,r}\) is an orthonormal basis of the degree-\(j\)
spherical harmonics. The dimension is the dimension of homogeneous
polynomials of degree \(j\) minus that of degree \(j-2\),
giving \(N_{D,j}\) in the main text. These are the standard harmonic
decomposition and addition theorem
\citep{atkinson2012spherical}.

The first coordinate of a uniform point on this sphere has density
\[
 p_D(t)=\frac{\Gamma(D/2)}{\sqrt{\pi}\Gamma((D-1)/2)}
             (1-t^2)^{(D-3)/2},\qquad -1<t<1.
\]
Equation~\eqref{eq:addition} implies
\(\int Q_j^2p_D=1/N_{D,j}\), and different degrees are orthogonal.
Expanding the polynomial \(F\) in the basis \(Q_0,\ldots,Q_k\),
then using~\eqref{eq:addition}, proves that the eigenvalue on
degree \(j\) is
\begin{equation}\label{eq:funk-hecke}
 \eta_j=\int_{-1}^1F(t)Q_j(t)p_D(t)\,dt .
\end{equation}
This is the polynomial case of the Funk--Hecke formula.

The monomial integrals needed in~\eqref{eq:funk-hecke} are
\begin{equation}\label{eq:monomial-integral}
 \int_{-1}^1t^\ell Q_j(t)p_D(t)\,dt
 =
 \begin{cases}
 \displaystyle
 \frac{(j+2r)!}{2^r r!\prod_{a=0}^{j+r-1}(D+2a)},
       &\ell=j+2r,\quad r\geq0,\\
 0,&\ell<j\text{ or }\ell-j\text{ is odd}.
 \end{cases}
\end{equation}
To check the constants, the normalized Rodrigues identity is
\[
 Q_j(t)(1-t^2)^{(D-3)/2}
 =\frac{(-1)^j}{2^j((D-1)/2)_j}
       \frac{d^j}{dt^j}(1-t^2)^{j+(D-3)/2},
\]
where \((a)_j=\Gamma(a+j)/\Gamma(a)\).
Integrating by parts \(j\) times gives zero for \(\ell<j\);
parity gives zero for odd \(\ell-j\).
For \(\ell=j+2r\), all boundary terms vanish because \(D\geq3\),
and the remaining integral is
\[
 \frac{\Gamma(D/2)}{\sqrt{\pi}\Gamma((D-1)/2)}
 \frac{(j+2r)!}{(2r)!\,2^j((D-1)/2)_j}
 \mathrm B\!\left(r+\frac12,j+\frac{D-1}{2}\right).
\]
Using
\(\Gamma(r+1/2)/\sqrt{\pi}=(2r)!/(4^r r!)\)
reduces this to~\eqref{eq:monomial-integral}.
Expanding \(F\) by the binomial theorem gives~\eqref{eq:eigenvalues}.
Every summand there is nonnegative. The formula also applies to
\(\lambda=0,1\), with zero eigenvalues omitted from the positive spectrum.
Finally
\(\tr(T)=\E_W\norm{f_W}^2=1\), proving the trace identity.

\subsection{Projection and sharpness}

For every fixed span \(S\) and every \(\widehat f\in S\),
orthogonal projection in \(L^2(P_X)\) gives
\[
 \norm{\widehat f-f_w}^2
 \geq\norm{f_w-P_Sf_w}^2
 =1-\norm{P_Sf_w}^2.
\]
Conditional on the input information selecting \(S\), \(W\) is
still uniform, so the expected captured energy is \(\tr(P_ST)\).
Let \(e_\ell\) be orthonormal eigenvectors for the positive spectrum
of \(T\). Set \(b_\ell=\norm{P_Se_\ell}^2\).
Then \(0\leq b_\ell\leq1\) and \(\sum_\ell b_\ell\leq M\), whence
\[
 \tr(P_ST)=\sum_\ell\nu_\ell b_\ell
       \leq\sum_{\ell=1}^M\nu_\ell .
\]
Integrating over input data proves~\eqref{eq:rank-bound}, regardless
of how labels determine the coefficients of \(\widehat f\).
Choosing the span of the leading eigenvectors and using the
population projection attains equality as an approximation problem.

To obtain~\eqref{eq:top-harmonic}, retain only the energy in the
degree-\(k\) target eigenspace, of dimension \(N_{D,k}\) and
eigenvalue \(\eta_k\). A rank-\(M\) projection captures at most
\(M\eta_k\) from it. For~\eqref{eq:top-weight}, the harmonic dimension has
the closed form
\(k!\,N_{D,k}=(D+2k-2)\prod_{i=1}^{k-1}(D+i-2)\), by the binomial difference formula. Since
\(\eta_k\prod_{a=0}^{k-1}(D+2a)=k!(1-\lambda)^k\) and the factor
\(D+2k-2\) cancels,
\[
 N_{D,k}\eta_k=(1-\lambda)^k\prod_{a=0}^{k-2}\frac{D+a-1}{D+2a}
 =(1-\lambda)^k\prod_{a=0}^{k-2}\Big(1-\frac{a+1}{D+2a}\Big).
\]
Each factor lies in \([0,1]\) for every \(D\geq1\), so the Weierstrass
product inequality \(\prod(1-x_a)\geq1-\sum x_a\) gives the lower bound
\((1-\lambda)^k(1-\sum_{a=0}^{k-2}(a+1)/D)\), which
is~\eqref{eq:top-weight}. Each factor tends to one, so the total weight
tends to \((1-\lambda)^k\).
Corollary~\ref{cor:failure} uses the bounded approximation error to prove
the probability statement, allowing the learned predictor's risk to be
unbounded.

\subsection{Exact rational verification}\label{app:exact}

We verify Theorem~\ref{thm:spectrum} on the \(L^2(P_X)\) side, independently
of the spherical calculation. In whitened coordinates with the spike as the
first axis, the target is \(h_k(u_W^\top Z)\) with
\(u_W=(\sqrt\lambda,\sqrt{1-\lambda}\,W)\). In the orthonormal multivariate
Hermite basis \(H_\alpha\), \(|\alpha|=k\), its coefficients are
\(\sqrt{k!/\alpha!}\,u_W^\alpha\). Thus \(T\) restricted to the degree-\(k\)
chaos is \(\mathsf D\mathsf M\mathsf D\), where
\(\mathsf M_{\alpha\beta}=\E_W u_W^{\alpha+\beta}\) and
\(\mathsf D=\mathrm{diag}(\sqrt{k!/\alpha!})\). The matrix
\(\mathsf N=\mathsf M\mathsf D^2\) is similar to \(T\) and rational when
\(\lambda\) is, because uniform spherical monomial moments are
\(\prod_i(\gamma_i-1)!!/\prod_{a<|\gamma|/2}(D+2a)\) for even exponents
and zero otherwise. For each case in Table~\ref{tab:spectrum}, exact
rational arithmetic verifies the following identities. First,
\(\mathsf N\prod_j(\mathsf N-\eta_jI)=0\) over the distinct positive
\(\eta_j\) of~\eqref{eq:eigenvalues}, so every eigenvalue lies in
\(\{0\}\cup\{\eta_j\}\). Second, \(\tr\mathsf N^r=\sum_jN_{D,j}\eta_j^r\) for
\(r\) up to the number of distinct positive eigenvalues; by a Vandermonde
argument this fixes the multiplicities. Third, \(\tr\mathsf N=1\). The cases
include orderings in which lower harmonic degrees carry larger eigenvalues,
for example \(\eta_1=1/8>\eta_3=1/32\) at \(k=3,\lambda=0,d=5\).

\begin{table}[H]
\centering
\scriptsize
\begin{tabular}{cccccll}
\toprule
\(d\) & \(k\) & \(\lambda\) & chaos dim. & rank & positive eigenvalues\(^{(\text{mult.})}\) & exact\\
\midrule
5 & 2 & 0 & 15 & 10 & \(1/4^{(1)}, 1/12^{(9)}\) & yes \\
5 & 2 & 1/3 & 15 & 14 & \(2/9^{(1)}, 1/9^{(4)}, 1/27^{(9)}\) & yes \\
5 & 3 & 0 & 35 & 20 & \(1/8^{(4)}, 1/32^{(16)}\) & yes \\
6 & 3 & 2/5 & 56 & 50 & \(94/625^{(1)}, 333/4375^{(5)}, 108/4375^{(14)}, 18/4375^{(30)}\) & yes \\
5 & 4 & 1/4 & 70 & 55 & \(197/2048^{(1)}, 33/512^{(4)}, 153/4096^{(9)}, 27/2048^{(16)}, 81/20480^{(25)}\) & yes \\
6 & 4 & 0 & 126 & 70 & \(3/35^{(1)}, 4/105^{(14)}, 8/1155^{(55)}\) & yes \\
\bottomrule
\end{tabular}
\caption{Exact verification of the spectrum~\eqref{eq:eigenvalues} on the
degree-\(k\) Gaussian chaos (\texttt{spectrum\_exact.py}). ``Rank'' is the
number of positive eigenvalues with multiplicity.}
\label{tab:spectrum}
\end{table}

\section{Finite unlabeled data: covariance and PCA}\label{app:covariance}

\begin{lemma}[Gaussian covariance control]\label{lem:covariance}
For \(n_u\) independent \(N(0,\Sigma)\) samples, the \(e\) of
Theorem~\ref{thm:upper} satisfies
\[
 \Prob\{\norm{\widehat\Sigma-\Sigma}_{\op}>e\}\leq\gamma/2.
\]
\end{lemma}
\begin{proof}
Write \(X_i^u=\Sigma^{1/2}G_i\), with independent standard
Gaussian \(G_i\), and \(C=n_u^{-1}\sum_iG_iG_i^\top\).
For each fixed unit \(z\), \(n_u z^\top Cz\) is chi-square
with \(n_u\) degrees of freedom. Its moment generating function,
or Chernoff's inequality applied to
\[
 \log\E e^{s(Q-n_u)}
 =n_u[-s-\tfrac12\log(1-2s)]
 \leq\frac{n_us^2}{1-2s}\quad(0<s<1/2),
\]
and \(\log\E e^{-s(Q-n_u)}\leq n_us^2\), gives
\[
 \Prob\{|z^\top(C-\Id)z|>
             2\sqrt{t/n_u}+2t/n_u\}\leq2e^{-t}.
\]
For the upper tail, substitution
\(s=\sqrt{t/n_u}/(1+2\sqrt{t/n_u})\) suffices; for the lower
tail use \(s=\sqrt{t/n_u}\).

A \(1/4\)-net of the Euclidean unit sphere with at most \(9^d\)
points exists by the volume-packing bound.
For any symmetric \(B_0\), approximation of a maximizing unit
vector by the net gives
\(\norm{B_0}_{\op}\leq2\max_{\rm net}|z^\top B_0z|\).
A union bound with \(t=t_0=d\log9+\log(4/\gamma)\) therefore gives
\[
 \norm{C-\Id}_{\op}
 \leq4\left(\sqrt{t_0/n_u}+t_0/n_u\right)
\]
except with probability at most \(\gamma/2\).
Congruence by \(\Sigma^{1/2}\), whose squared norm is \(1+\kappa\),
proves the lemma.
\end{proof}

\begin{lemma}[Initialization and moment amplitude]\label{lem:pca}
On the event
\(\norm{\widehat\Sigma-\Sigma}_{\op}\leq e\), if
\(e\leq1/8\) and \(e\leq\kappa\rho/8\), then
\(\widehat\Sigma\) is positive definite and
\[
 \min_\pm\norm{\widehat v\mp v}\leq2e/\kappa,\qquad
 |\widehat v^\top\Sigma a_w|\geq\rho/2 .
\]
Consequently the scalar
\(A=\sqrt{k!}(\widehat v^\top\Sigma a_w)^{k-1}\) has
\(|A|\geq A_{\min}\).
\end{lemma}
\begin{proof}
Write \(E_0=\widehat\Sigma-\Sigma\).
The minimum eigenvalue is at least \(1-e>0\), while the largest
eigenvalue \(\widehat\lambda\) is at least \(1+\kappa-e\), by
testing the vector \(v\).
Projecting
\(\widehat\Sigma\widehat v=\widehat\lambda\widehat v\)
onto \(v^\perp\) yields
\[
 (\widehat\lambda-1)(\Id-vv^\top)\widehat v
          =(\Id-vv^\top)E_0\widehat v .
\]
Thus the sine of the angle to the line spanned by \(v\) is at
most \(e/(\kappa-e)\). Since \(e\leq\kappa/8\), choosing a sign
only for the analysis gives
\(\norm{\widehat v-v}\leq\sqrt2 e/(\kappa-e)<2e/\kappa\).
The algorithm accepts either sign; we choose one here for the analysis.

Let \(s_w=\sqrt{1+\kappa\rho^2}\). Then
\[
 v^\top\Sigma a_w=(1+\kappa)\rho/s_w
        \geq\rho\sqrt{1+\kappa},\qquad
 \norm{\Sigma a_w}\leq\sqrt{1+\kappa}.
\]
The second inequality follows from
\(\Sigma^2\preceq(1+\kappa)\Sigma\) and
\(a_w^\top\Sigma a_w=1\).
For the analysis-aligned initializer,
\[
 \widehat v^\top\Sigma a_w
 \geq\sqrt{1+\kappa}(\rho-2e/\kappa)
 \geq\tfrac34\rho\sqrt{1+\kappa}\geq\rho/2 .
\]
Taking absolute values covers either actual sign.
\end{proof}

\section{The supervised moment and robust aggregation}\label{app:moment}

\begin{lemma}[Raw moment and second moment]\label{lem:moment}
For every deterministic unit \(h\), under~\eqref{eq:model},
\[
 \E[Y(h^\top X)^{k-1}X]
   =\sqrt{k!}(h^\top\Sigma a_w)^{k-1}\Sigma a_w .
\]
The score has
\[
 \E\norm{Y(h^\top X)^{k-1}X-\E[Y(h^\top X)^{k-1}X]}^2
 \leq V_k(1+\sigma^2)(1+\kappa)^k d .
\]
Both statements hold conditionally for an initializer obtained
from the independent unlabeled split.
\end{lemma}
\begin{proof}
Put \(q=h^\top\Sigma a_w\), \(\tau_h^2=h^\top\Sigma h\), and use
\(a_w^\top\Sigma a_w=1\). Gaussian differentiation gives
\[
 \E[X\exp(t a_w^\top X-t^2/2+s h^\top X)]
 =(t\Sigma a_w+s\Sigma h)
                     \exp(qts+\tau_h^2s^2/2).
\]
The coefficient of \(t^ks^{k-1}\) on the right is
\(\Sigma a_w q^{k-1}/(k-1)!\); the second vector term cannot
contribute because its power of \(s\) is too large.
On the left this coefficient is
\(\E[X\mathrm{He}_k(a_w^\top X)(h^\top X)^{k-1}]
  /(k!(k-1)!)\).
Multiplication and division by \(\sqrt{k!}\) prove the mean
identity. The noise contribution vanishes by independence and
zero mean.

For the second moment, write \(X=\Sigma^{1/2}G\), where \(G\)
is a standard Gaussian vector. The scalar
\(U=a_w^\top X\) is standard Gaussian, and
\(h^\top X=\tau_h V_0\) for a standard Gaussian \(V_0\), with
\(\tau_h^2\leq1+\kappa\). We allow dependence between these variables and the coordinates of \(G\).
Using \(\norm{X}^2\leq(1+\kappa)\norm{G}^2\), then H\"older's
inequality with three equal exponents, gives
\[
 \E[h_k(U)^2 V_0^{2k-2}G_j^2]
 \leq(\E h_k(U)^6)^{1/3}
      (\E V_0^{6k-6})^{1/3}(\E G_j^6)^{1/3}
 =(\E h_k(G_1)^6)^{1/3}(15m_{6k-6})^{1/3}.
\]
For the independent noise contribution, Cauchy--Schwarz gives
\(\E[V_0^{2k-2}G_j^2]\leq(3m_{4k-4})^{1/2}\).
The mixed signal--noise term is zero. Summing over \(d\)
coordinates and using the definition of \(V_k\) bounds the
uncentered score second moment by \(V\). Subtracting the squared
mean can only reduce it.
\end{proof}

\begin{lemma}[Block-medoid concentration]\label{lem:medoid}
Let \(Z_1,\ldots,Z_n\) be independent identically distributed vectors
with mean \(m\) and
\(\E\norm{Z_i-m}^2\leq V\).
Let \(B\) be odd, \(n\geq2B\), and apply the block selector in
Algorithm 1. Then
\[
 \Prob\{\norm{\widehat m-m}>12\sqrt{VB/n}\}
       \leq \exp(-9B/32).
\]
\end{lemma}
\begin{proof}
Let \(t=\lfloor n/B\rfloor\) and \(r=\sqrt{8V/t}\).
Each block mean has squared mean error at most \(V/t\).
Markov's inequality gives probability at most \(1/8\) of lying
outside the radius-\(r\) ball about \(m\).
The block events are independent. Hoeffding's inequality bounds
the probability that at least half the block means are bad by
\(\exp[-2B(1/2-1/8)^2]=\exp(-9B/32)\).

On the complementary event, more than half the means are good.
Every good mean has median distance at most \(2r\) to the other
means, including itself. The selected mean therefore has median
distance at most \(2r\). Its radius-\(2r\) ball contains more than
half the block means and must intersect the good set. The selected
mean is consequently within \(3r\) of \(m\).
Since \(t\geq n/(2B)\), \(3r\leq12\sqrt{VB/n}\).
\end{proof}

\begin{proof}[Proof of Proposition~\ref{prop:mean}]
Conditional on the unlabeled split, the plain mean of the \(n\) independent
scores has \(\E\norm{\widehat m-m}^2\leq V/n\) by Lemma~\ref{lem:moment}.
Chebyshev's inequality gives
\(\Prob\{\norm{\widehat m-m}>r'_n\}\leq V/(n{r'_n}^2)=\gamma/2\).
The proof of Theorem~\ref{thm:upper} applies with \(r_n\) replaced
by \(r'_n\). For the budget,
\(r'_n/A_{\min}\leq\sqrt\epsilon/(16L_k)\) is equivalent
to~\eqref{eq:mean-budget}, and the remainder follows the proof of
Corollary~\ref{cor:budgets}.
\end{proof}

\begin{proof}[Proof of Proposition~\ref{prop:mean-hp}]
Condition on the unlabeled split \(\mathcal F_u\), and write
\(X_i=\Sigma^{1/2}G_i\) and \(\xi_i=\sigma\eta_i\) for independent standard
Gaussian variables \(\mathcal G=(G_1,\ldots,G_n,\eta_1,\ldots,\eta_n)\)
independent of \(\mathcal F_u\). Let
\(S_n=n^{-1}\sum_{i=1}^n(Z_i-m)\in\R^d\). For each coordinate
\(j\in\{1,\ldots,d\}\),
\[
 Z_{i,j}=\big(h_k(a^\top G_i)+\sigma\eta_i\big)
         (h^\top G_i)^{k-1}(\Sigma^{1/2}G_i)_j
\]
is a polynomial in \(\mathcal G\) of total degree at most
\(\max\{k,1\}+(k-1)+1=2k\) (since \(k\geq2\)). Hence \(S_{n,j}\) belongs to
the inhomogeneous Gaussian Wiener chaos of order at most \(2k\). By
Bonami--Beckner Gaussian hypercontractivity
\citep[Theorem~5.10]{janson1997gaussian}, for every \(p\geq2\),
\[
 \norm{S_{n,j}}_{L^p(\mathcal F_u)}
 \leq (p-1)^k\norm{S_{n,j}}_{L^2(\mathcal F_u)}.
\]
Since \(p/2\geq1\), Minkowski's inequality in \(L^{p/2}\) yields
\begin{align*}
 \norm{\norm{S_n}_2}_{L^p(\mathcal F_u)}^2
 &=\norm{\sum_{j=1}^d S_{n,j}^2}_{L^{p/2}(\mathcal F_u)}
 \leq\sum_{j=1}^d\norm{S_{n,j}^2}_{L^{p/2}(\mathcal F_u)} \\
 &=\sum_{j=1}^d\norm{S_{n,j}}_{L^p(\mathcal F_u)}^2
 \leq(p-1)^{2k}\sum_{j=1}^d\E[S_{n,j}^2\mid\mathcal F_u].
\end{align*}
By independence across \(i=1,\ldots,n\) and Lemma~\ref{lem:moment},
\(\sum_{j=1}^d\E[S_{n,j}^2\mid\mathcal F_u]
 =\E[\norm{Z_1-m}^2\mid\mathcal F_u]/n\leq V/n\).
Taking \(p=\max\{2,\log(2/\gamma)\}\) and \(r_n^{\rm hp}=e(p-1)^k\sqrt{V/n}\),
Markov's inequality at power \(p\) gives
\[
 \Prob\big\{\norm{S_n}_2>r_n^{\rm hp}\mid\mathcal F_u\big\}
 \leq\frac{\E[\norm{S_n}_2^p\mid\mathcal F_u]}{(r_n^{\rm hp})^p}
 \leq e^{-p}\leq\frac{\gamma}{2}.
\]
The proof of Theorem~\ref{thm:upper} and Corollary~\ref{cor:budgets} now
applies with \(r_n^{\rm hp}\) in place of \(r_n\); requiring
\(r_n^{\rm hp}/A_{\min}\leq\sqrt\epsilon/(16L_k)\) yields~\eqref{eq:mean-hp-budget}.
\end{proof}

\section{Normalization, prediction, and the upper theorem}\label{app:upper}

\begin{lemma}[Empirical correction and normalization]\label{lem:normalization}
Suppose \(\norm{\widehat\Sigma-\Sigma}_{\op}\leq e\),
\(\Sigma\succeq\Id\), \(a_w^\top\Sigma a_w=1\), and
\[
 m=A\Sigma a_w,\qquad A\ne0,\qquad
 \norm{\widehat m-m}\leq r,\qquad
 \zeta=e+r/|A|\leq1/8.
\]
The correction and normalization of Algorithm 1 are well-defined.
Writing \(a=\Sigma^{1/2}a_w\), they obey
\[
 \norm{\Sigma^{1/2}\widehat a-\operatorname{sign}(A)a}
       \leq8\zeta,\qquad
 \norm{\Sigma^{1/2}\widehat a}<2 .
\]
\end{lemma}
\begin{proof}
Let \(C=\Sigma^{-1/2}\widehat\Sigma\Sigma^{-1/2}\). Then
\(\norm{C-\Id}_{\op}\leq e\).
Set \(b=\Sigma^{1/2}\widehat\Sigma^{-1}\widehat m/A\).
With \(q=\Sigma^{-1/2}(\widehat m-m)/A\), we have
\(b=C^{-1}(a+q)\) and \(\norm q\leq r/|A|\). Hence
\[
 r_0:=\norm{b-a}
 \leq\frac{e+r/|A|}{1-e}
 \leq\frac87\zeta\leq\frac17 .
\]
Let \(c=\sqrt{b^\top Cb}\). Then
\[
 c\geq\sqrt{1-e}(1-r_0)
   \geq\sqrt{7/8}\,(6/7)>3/4,\qquad
 |c-1|\leq e(1+r_0)+r_0 .
\]
The latter inequality follows from
\(|c-\norm b|\leq e\norm b\).
The output in population whitened coordinates is
\(\operatorname{sign}(A)b/c\), and
\[
 \norm{b/c-a}
 \leq\frac{2r_0+e(1+r_0)}c
 \leq\frac43\left(\frac{16}7\zeta+\frac87\zeta\right)
 =\frac{32}7\zeta\leq8\zeta .
\]
Also \(\norm{b/c}\leq(1-e)^{-1/2}\leq\sqrt{8/7}<2\).
In particular \(b\ne0\), so the algorithm's normalization cannot
declare failure on this event.
\end{proof}

\begin{lemma}[Hermite prediction perturbation]\label{lem:prediction}
For \(G\sim N(0,\Id_d)\) and \(\norm a,\norm b\leq2\),
\[
 \norm{h_k(a^\top G)-h_k(b^\top G)}_{L^2}
             \leq L_k\norm{a-b}.
\]
\end{lemma}
\begin{proof}
The explicit polynomial expansion of \(h_j\) and the triangle
inequality in \(L^4\) give, for \(0\leq r\leq2\),
\[
 \norm{h_j(rG_1)}_{L^4}
 \leq\frac1{\sqrt{j!}}
 \sum_{\ell=0}^{\lfloor j/2\rfloor}
 \frac{j!\,2^{j-2\ell}m_{4(j-2\ell)}^{1/4}}
             {2^\ell\ell!(j-2\ell)!}
 =H_j .
\]
Put \(a_t=b+t(a-b)\), so \(\norm{a_t}\leq2\), and use
\(h'_k=\sqrt{k}\,h_{k-1}\).
The fundamental theorem of calculus, Minkowski's inequality,
and H\"older's inequality yield
\[
\begin{aligned}
 \norm{h_k(a^\top G)-h_k(b^\top G)}_{L^2}
 &\leq\sqrt{k}\int_0^1
       \norm{((a-b)^\top G)h_{k-1}(a_t^\top G)}_{L^2}\,dt\\
 &\leq\sqrt{k}\,3^{1/4}\norm{a-b}\,H_{k-1}
 =L_k\norm{a-b}.
\end{aligned}
\]
H\"older's inequality allows dependence between the two factors.
\end{proof}

\begin{proof}[Proof of Theorem~\ref{thm:upper}]
By Lemma~\ref{lem:covariance}, the unlabeled covariance event fails
with probability at most \(\gamma/2\). On it, the hypotheses of
Lemma~\ref{lem:pca} hold because \(e\leq\zeta\leq1/8\).
Conditional on the entire unlabeled split, the labeled scores are
independent and satisfy Lemma~\ref{lem:moment}. Their mean is
\(A\Sigma a_w\), with \(|A|\geq A_{\min}\).
Lemma~\ref{lem:medoid} therefore bounds their aggregation error by
\(r_n\) except with conditional probability
\[
 e^{-9B/32}\leq(\gamma/2)^{9/4}\leq\gamma/2,
\]
since \(B\geq8\log(2/\gamma)\).
The union bound gives the two events simultaneously with probability
at least \(1-\gamma\).

On their intersection, Lemma~\ref{lem:normalization} applies with
\(e+r_n/|A|\leq\zeta\). If \(k\) is odd, \(k-1\) is even and
\(A>0\). If \(k\) is even, \(h_k\) is even, so multiplication of
the target index by \(\operatorname{sign}(A)\) does not change the
target function. Lemma~\ref{lem:prediction}, in the population
whitened coordinates, now gives
\(\risk_w(\widehat f)\leq L_k^2(8\zeta)^2\).
All lower bounds on the normalization are strictly positive, so the
algorithm also returns a predictor on this event.
\end{proof}

\begin{proof}[Proof of Corollary~\ref{cor:budgets}]
The constant \(H_{k-1}\) is at least
\(\norm{h_{k-1}(G)}_{L^4}\geq1\), so \(L_k\geq1\) and
\(\tau\leq1/16\).
The specified unlabeled budget gives
\[
 e\leq\tau/2+\tau^2/[16(1+\kappa)]\leq\tau.
\]
The labeled budget gives
\(r_n/A_{\min}\leq\sqrt{\epsilon}/(16L_k)\).
Consequently
\(\zeta\leq\sqrt{\epsilon}/(8L_k)\leq1/8\) and
\(e\leq\kappa\rho/8\). Substitution into
Theorem~\ref{thm:upper} proves the risk guarantee.
Expanding \(t_0,B,V,A_{\min}\) gives the displayed sufficient orders;
the constants depend only on \(k\).
\end{proof}

\section{Block-decomposed finite-sample structured covariance proof}\label{app:structured-finite}

\begin{proof}[Proof of Theorem~\ref{thm:structured-finite}]
Decompose each unlabeled covariate along \(\spanof(v)\oplus v^\perp\) as
\(X_i^u=\sqrt{1+\kappa}\,g_i v+Z_i^\perp\), where \(g_i\sim N(0,1)\) and
\(Z_i^\perp\sim N(0,I_d-vv^\top)\) are mutually independent across
\(i=1,\ldots,n_u\). Put \(Q=\sum_{i=1}^{n_u}g_i^2\sim\chi^2_{n_u}\) and
\(u=n_u^{-1}\sum_{i=1}^{n_u}g_i Z_i^\perp\in v^\perp\). Then
\[
 \widehat\Sigma-\Sigma
 =\underbrace{(1+\kappa)\Big(\frac{Q}{n_u}-1\Big)vv^\top}_{\Delta_{11}}
 +\underbrace{\sqrt{1+\kappa}\,(vu^\top+uv^\top)}_{\Delta_{12}}
 +\underbrace{\Big(\frac1{n_u}\sum_{i=1}^{n_u}Z_i^\perp(Z_i^\perp)^\top-(I_d-vv^\top)\Big)}_{\Delta_{22}}.
\]
Control the three blocks with failure budget \(\gamma/6\) each:
\begin{enumerate}
\item By the \(\chi^2_{n_u}\) tail in the proof of Lemma~\ref{lem:covariance}
with \(t_1=\log(12/\gamma)\),
\(\mathcal E_1=\{|Q/n_u-1|\leq\delta_1\}\) fails with probability at most
\(2e^{-t_1}=\gamma/6\).
\item Conditional on \((g_1,\ldots,g_{n_u})\),
\(u\sim N(0,(Q/n_u^2)(I_d-vv^\top))\), so
\(\norm{u}_2^2=(Q/n_u^2)\widetilde Q\) where \(\widetilde Q\sim\chi^2_D\)
is independent of \(Q\). The upper \(\chi^2_D\) tail gives
\(\Prob\{\widetilde Q>D+2\sqrt{Dt_1}+2t_1\}\leq e^{-t_1}=\gamma/12<\gamma/6\).
Since \(D+2\sqrt{Dt_1}+2t_1\leq(\sqrt D+\sqrt{2t_1})^2\), on \(\mathcal E_1\)
the event \(\mathcal E_2=\{\norm{u}_2\leq\delta_2\}\) holds except with
probability at most \(\gamma/6\), and
\(\norm{\Delta_{12}}_{\op}=\sqrt{1+\kappa}\norm{u}_2\leq\sqrt{1+\kappa}\,\delta_2\).
\item Applying Lemma~\ref{lem:covariance} on \(v^\perp\cong\R^D\) with
\(\kappa=0\) and \(t_2=D\log9+\log(12/\gamma)\), the event
\(\mathcal E_3=\{\norm{\Delta_{22}}_{\op}\leq\delta_3\}\) fails with
probability at most \(2\cdot9^D e^{-t_2}=\gamma/6\).
\end{enumerate}
Hence \(\mathcal E=\mathcal E_1\cap\mathcal E_2\cap\mathcal E_3\) has
probability at least \(1-\gamma/2\). On \(\mathcal E\),
\(\norm{\widehat\Sigma-\Sigma}_{\op}\leq E_{\rm sp}\), so Weyl's inequality
gives \(|\widehat\lambda-(1+\kappa)|\leq E_{\rm sp}\). Since
\(E_{\rm sp}+\delta_3\leq\kappa/2\), we have
\(\widehat\lambda-1\geq\kappa-E_{\rm sp}\geq\kappa/2>0\), so
\(\widehat\kappa=\widehat\lambda-1\) obeys
\(|\widehat\kappa-\kappa|\leq E_{\rm sp}\) and
\(\widehat\kappa\leq\frac32\kappa\), and
\(\widehat S=I+\widehat\kappa\widehat v\widehat v^\top\succeq I\) is
positive definite.

Choose the analysis sign with \(\widehat v^\top v=\cos\theta\geq0\), and
write \(\widehat v=(\cos\theta)v+(\sin\theta)u_\perp\) with unit
\(u_\perp\in v^\perp\). Projecting
\(\widehat\Sigma\widehat v=\widehat\lambda\widehat v\) onto \(v^\perp\)
annihilates \(\Delta_{11}\) and yields
\[
 (\widehat\lambda-1)\widehat v_\perp
 =\Delta_{21}\widehat v_1+\Delta_{22}\widehat v_\perp,
\]
where \(\Delta_{21}=\sqrt{1+\kappa}\,u v^\top\). Taking norms gives
\((\widehat\lambda-1-\norm{\Delta_{22}}_{\op})\sin\theta
 \leq\sqrt{1+\kappa}\norm{u}_2\cos\theta\).
Since \(\widehat\lambda-1-\norm{\Delta_{22}}_{\op}
 \geq\kappa-E_{\rm sp}-\delta_3\geq\kappa/2\) and \(\cos\theta\leq1\),
\[
 \sin\theta\leq\frac{2\sqrt{1+\kappa}\,\delta_2}{\kappa}=s_{\rm pca}.
\]
Now form \(C_{\rm str}=\Sigma^{-1/2}\widehat S\Sigma^{-1/2}\). Since
\(\Sigma^{-1/2}\widehat v=\frac{\cos\theta}{\sqrt{1+\kappa}}v+(\sin\theta)u_\perp\),
\[
 C_{\rm str}-I
 =\alpha_{11}vv^\top+\alpha_{12}(vu_\perp^\top+u_\perp v^\top)+\alpha_{22}u_\perp u_\perp^\top,
\]
with
\[
 \alpha_{11}=\frac{\widehat\kappa\cos^2\theta-\kappa}{1+\kappa},\qquad
 \alpha_{12}=\frac{\widehat\kappa\cos\theta\sin\theta}{\sqrt{1+\kappa}},\qquad
 \alpha_{22}=\widehat\kappa\sin^2\theta .
\]
Using \(|\widehat\kappa-\kappa|\leq E_{\rm sp}\),
\(\widehat\kappa\leq\frac32\kappa\), and \(\sin\theta\leq s_{\rm pca}\):
\begin{align*}
 |\alpha_{11}|&\leq\frac{E_{\rm sp}+\kappa\sin^2\theta}{1+\kappa}
 \leq\delta_1+\frac{\delta_2}{\sqrt{1+\kappa}}+\frac{\delta_3}{1+\kappa}+s_{\rm pca}^2,\\
 |\alpha_{12}|&\leq\frac{3\kappa}{2\sqrt{1+\kappa}}\,s_{\rm pca}=3\delta_2,\\
 |\alpha_{22}|&\leq\frac32\kappa\,s_{\rm pca}^2=6\frac{1+\kappa}{\kappa}\delta_2^2 .
\end{align*}
Thus \(\norm{C_{\rm str}-I}_{\op}\leq|\alpha_{11}|+|\alpha_{12}|+|\alpha_{22}|\leq e_{\rm str}\).

For the moment amplitude, note that
\(v^\top\Sigma a_w\geq\rho\sqrt{1+\kappa}\) and
\(\norm{(I-vv^\top)\Sigma a_w}=\sqrt{(1-\rho^2)/(1+\kappa\rho^2)}\leq1\).
When \(s_{\rm pca}\leq\min\{\tfrac12,\tfrac14\rho\sqrt{1+\kappa}\}\), we
have \(\cos\theta\geq\sqrt3/2>3/4\) and
\[
 |\widehat v^\top\Sigma a_w|
 \geq\rho\sqrt{1+\kappa}\cos\theta-\sin\theta
 \geq\frac34\rho\sqrt{1+\kappa}-\frac14\rho\sqrt{1+\kappa}
 =\frac12\rho\sqrt{1+\kappa}\geq\frac\rho2,
\]
so \(|A|\geq A_{\min}\). Finally, the proof of Lemma~\ref{lem:normalization}
uses only \(\Sigma\succeq I\) and
\(\norm{\Sigma^{-1/2}\widehat S\Sigma^{-1/2}-I}_{\op}\leq e_{\rm str}\), so
it applies with \(\widehat S\) in place of \(\widehat\Sigma\) and
\(e_{\rm str}\) in place of \(e\). Combining with the labeled event
(probability at least \(1-\gamma/2\)) and Lemma~\ref{lem:prediction}
completes the proof.
\end{proof}

\section{Proof of the proportional limit}\label{app:limit}

Throughout this appendix, limits are taken in the regime of
Theorem~\ref{thm:limit}, and \(o_p(1)\) denotes a quantity tending to zero
in probability. Work in whitened coordinates \(G=\Sigma^{-1/2}X\), and let
\(a=\Sigma^{1/2}a_w\) be the unit target index. Then
\(C=\Sigma^{-1/2}\widehat\Sigma\Sigma^{-1/2}\) is \(n_u^{-1}\) times a
standard Wishart matrix with \(n_u\) degrees of freedom.

\begin{lemma}[Two Hermite identities]\label{lem:hermite-identities}
Let \(G\sim N(0,I_d)\), let \(a\) be a unit vector, and let \(u\in\R^d\).
Then \(\E[h_k(u^\top G)h_k(a^\top G)]=(a^\top u)^k\) and
\(\E h_k(u^\top G)^2=\Psi_k(\norm u)\). Consequently,
\[
 \E\big[(h_k(u^\top G)-h_k(a^\top G))^2\big]
 =\Psi_k(\norm u)-2(a^\top u)^k+1 .
\]
\end{lemma}

\begin{proof}
Write \(U=a^\top G\) and \(u^\top G=\alpha U+\beta U'\), with
\(\alpha=a^\top u\) and \(U'\) a standard Gaussian independent of \(U\).
For a polynomial \(\varphi\), the Rodrigues identity
\(\mathrm{He}_k\phi=(-1)^k\phi^{(k)}\) for the Gaussian density \(\phi\),
together with \(k\) integrations by parts, gives
\(\E[\varphi(U)h_k(U)]=\E[\varphi^{(k)}(U)]/\sqrt{k!}\). Apply this to
\(\varphi(U)=\E[h_k(\alpha U+\beta U')\mid U]\). Its \(k\)th derivative is
\(\alpha^k\) times the constant \(h_k^{(k)}=\sqrt{k!}\), which proves the
first identity. For the second, compare coefficients of \(t^k\) in
\(e^{trx-t^2/2}=e^{(tr)x-(tr)^2/2}e^{t^2(r^2-1)/2}\):
\[
 \mathrm{He}_k(rx)=\sum_{i=0}^{\lfloor k/2\rfloor}
   \frac{k!}{i!(k-2i)!}r^{k-2i}\Big(\frac{r^2-1}2\Big)^i\mathrm{He}_{k-2i}(x).
\]
Orthogonality, \(\E\mathrm{He}_j(G)\mathrm{He}_l(G)=j!{\bf1}_{j=l}\), then
gives \(\Psi_k(r)\).
\end{proof}

\begin{lemma}[Inverse Wishart quadratic forms]\label{lem:wishart}
\(\norm{C^{-1}}_{\op}=O_p(1)\), and for \(r\in\{1,2\}\),
\(d^{-1}\tr C^{-r}\to\mu_r\) in probability, with
\(\mu_1=(1-y)^{-1}\) and \(\mu_2=(1-y)^{-3}\). For every deterministic unit
vector \(a=a_d\), \(a^\top C^{-r}a\to\mu_r\) in probability.
\end{lemma}

\begin{proof}
The smallest eigenvalue of \(C\) converges to \((1-\sqrt y)^2>0\), and its
empirical spectral distribution converges to the Marchenko--Pastur law with
ratio \(y\) \citep{bai2010spectral}. Since \(x\mapsto x^{-r}\) is bounded and
continuous on a neighborhood of the limiting support, the normalized traces
converge to the inverse moments \(\int x^{-1}\,d\mathrm{MP}_y=(1-y)^{-1}\) and
\(\int x^{-2}\,d\mathrm{MP}_y=(1-y)^{-3}\). These values also follow from the
exact inverse Wishart moments
\(\E W^{-1}=I/(n_u-d-1)\) and
\(\E W^{-2}=(n_u-1)I/[(n_u-d)(n_u-d-1)(n_u-d-3)]\). The law of \(C\) is
invariant under conjugation by orthogonal matrices. Hence
\(a^\top C^{-r}a\) has the law of \(\xi^\top C^{-r}\xi\), with \(\xi\)
uniform on the sphere and independent of \(C\). Conditional on \(C\), this
has mean \(d^{-1}\tr C^{-r}\) and variance at most
\(2\norm{C^{-r}}_{\op}^2/d\).
\end{proof}

\begin{lemma}[Quadratic forms of an averaged score]\label{lem:qforms}
Conditional on a \(\sigma\)-field \(\mathcal F\), let
\(\zeta_1,\ldots,\zeta_t\) be independent identically distributed centered
vectors in \(\R^d\). Suppose their covariance is
\(K=\varkappa\Pi+K_3\), where \(\Pi\) is an \(\mathcal F\)-measurable
orthogonal projection of corank at most three, \(K_3=(I-\Pi)K_3(I-\Pi)\),
\(\varkappa+\norm{K_3}_{\op}=O_p(1)\), and \(\E[\norm{\zeta_1}^4\mid\mathcal F]=O_p(d^2)\).
Let \(q=t^{-1}\sum_i\zeta_i\), with \(t/d\) bounded away from zero and
infinity. Let \(M\) and the unit vector \(a\) be
\(\mathcal F\)-measurable, with \(\norm M_{\op}=O_p(1)\). Then
\[
 q^\top Mq=\frac{\varkappa\tr(M)}{t}+o_p(1),\qquad a^\top Mq=o_p(1).
\]
\end{lemma}

\begin{proof}
Conditionally, \(\E[q^\top Mq\mid\mathcal F]=\tr(MK)/t
=\varkappa\tr(M\Pi)/t+\tr(MK_3)/t\), and
\(|\tr(M(I-\Pi))|+|\tr(MK_3)|\leq3\norm M_{\op}(1+\norm{K_3}_{\op})\).
Split \(q^\top Mq\) into diagonal and off-diagonal parts. The diagonal part
has conditional variance at most
\(t^{-3}\norm M_{\op}^2\E[\norm{\zeta_1}^4\mid\mathcal F]=O_p(d^2/t^3)\).
The off-diagonal part has conditional variance
\(2t^{-4}t(t-1)\tr((MK)^2)\leq2t^{-2}\norm M_{\op}^2\norm K_F^2
=O_p(d/t^2)\). Both tend to zero, and Chebyshev's inequality gives the first
claim. The second follows from
\(\E[(a^\top Mq)^2\mid\mathcal F]=a^\top MKMa/t=O_p(1/t)\).
\end{proof}

\begin{proof}[Proof of Theorem~\ref{thm:limit}]
\emph{Step 1: algebraic reduction.} Let \(\widehat m\) be the aggregate
returned by steps 2--4: the plain mean if \(B=1\), and otherwise the
selected block mean. Let \(A=\sqrt{k!}(\widehat v^\top\Sigma a_w)^{k-1}\) and
\(q=\Sigma^{-1/2}(\widehat m-A\Sigma a_w)/A\). The calculation in the proof
of Lemma~\ref{lem:normalization} uses no property of \(\widehat m\), and it
shows that \(\Sigma^{1/2}\widehat a=\operatorname{sign}(A)u\) with
\[
 u=\frac{b}{\sqrt{b^\top Cb}},\qquad b=C^{-1}(a+q),
\]
whenever \(C\) is invertible and \(A,b\neq0\). By
Lemma~\ref{lem:hermite-identities}, and because the sign is irrelevant
(\(h_k\) is even for even \(k\), and \(A\geq0\) for odd \(k\)),
\(\risk_w(\widehat f)=\Psi_k(\norm u)-2(a^\top u)^k+1\). It therefore
suffices to find the limits of \(\norm u\) and \(a^\top u\).

\emph{Step 2: initialization.} Choose the analysis sign with
\(\widehat v^\top v\geq0\). By the spiked-covariance eigenvector limit
\citep{paul2007eigenstructure,benaych2011eigenvalues},
\((\widehat v^\top v)^2\to o^2>0\), since \(\kappa^2>y\). The unlabeled law
is invariant under rotations that fix \(v\). Hence the unit component
\(\tilde v\) of \(\widehat v\) orthogonal to \(v\) is uniformly distributed
on the unit sphere of \(v^\perp\), given \(\widehat v^\top v\). In
particular \(\tilde v^\top w=O_p(d^{-1/2})\). The vector
\(h=\Sigma^{1/2}\widehat v=(\widehat v^\top v)\sqrt{1+\kappa}\,v
+\sqrt{1-(\widehat v^\top v)^2}\,\tilde v\) satisfies
\(\widehat v^\top X=h^\top G\), \(h^\top a\to\tau_1\sqrt\lambda\), and
\(\norm h^2\to\tau_1^2+\tau_2^2\). Thus
\(A\to A_\infty=\sqrt{k!}(\tau_1\sqrt\lambda)^{k-1}>0\).

\emph{Step 3: score covariance.} Let \(\mathcal F\) be the
\(\sigma\)-field of the unlabeled split. Conditional on \(\mathcal F\),
the whitened scores \(S_i=Y_i(h^\top G_i)^{k-1}G_i\) are independent and
identically distributed with mean \(Aa\) (Lemma~\ref{lem:moment}). Let
\(\Pi\) project onto the orthogonal complement of
\(\spanof\{v,a,h\}\). For a unit \(z\) in that complement, \(z^\top G\) is a
standard Gaussian independent of \((a^\top G,h^\top G,\xi)\). Hence
\(\Pi\,\mathrm{Cov}(S)\Pi=\varkappa_dA^2\Pi\) and
\(\Pi\,\mathrm{Cov}(S)(I-\Pi)=0\), where
\(\varkappa_dA^2=\E[\{h_k(a^\top G)^2+\sigma^2\}(h^\top G)^{2k-2}\mid\mathcal F]\).
This expectation is a polynomial in the entries of the covariance matrix of
\((a^\top G,h^\top G)\), whose limit is that of
\((\sqrt\lambda G_1+\sqrt{1-\lambda}G_2,\ \tau_1G_1+\tau_2G_3)\). Therefore
\(\varkappa_d\to\Gamma_k\). The fourth-moment condition of
Lemma~\ref{lem:qforms} follows from Cauchy--Schwarz, Gaussian
hypercontractivity, and \(\E\xi^4<\infty\).

\emph{Step 4: limits.} Apply Lemma~\ref{lem:qforms} to the
\(t=n\) normalized scores (\(B=1\)) or to the \(t=\lfloor n/B\rfloor\)
scores of each block. In either case \(t/d\to c/B\). With
\(M\in\{C^{-1},C^{-2}\}\) and Lemma~\ref{lem:wishart},
\[
 q^\top C^{-r}q\to\frac{B\Gamma_k}{c}\mu_r,\qquad
 a^\top C^{-r}q\to0,\qquad a^\top C^{-r}a\to\mu_r .
\]
Expanding \(b=C^{-1}(a+q)\) gives
\(\norm b^2\to\mu_2(1+B\Gamma_k/c)\),
\(b^\top Cb\to\mu_1(1+B\Gamma_k/c)\), and \(a^\top b\to\mu_1\). Hence
\(\norm u^2\to\mu_2/\mu_1=(1-y)^{-2}\), and
\((a^\top u)^2\to\mu_1/(1+B\Gamma_k/c)=[(1-y)(1+B\Gamma_k/c)]^{-1}\).
In particular \(b\neq0\) and \(C\) is invertible with probability tending
to one. Continuity of \((r,s)\mapsto\Psi_k(r)-2s^k+1\) proves the claim for
the plain mean and for each fixed block.

\emph{Step 5: the medoid.} Let \(u_j\) be the output computed from block
\(j\). Each \(\risk(u_j)\) converges in probability to the same limit, and
\(B\) is fixed, so \(\max_j|\risk(u_j)-R_\infty(c/B,c_u)|\to0\). The
medoid's output is \(u_{\widehat\jmath}\) for a data-dependent
\(\widehat\jmath\in\{1,\ldots,B\}\), so its risk has the same limit. The
fewer than \(B\) discarded labels do not affect the limit.
\end{proof}

\begin{proof}[Proof of Theorem~\ref{thm:structured-limit}]
Write \(a_w=(\rho v+\sqrt{1-\rho^2}\,w)/\sqrt{A_0}\),
\(b=\Sigma a_w\), and \(H=\widehat S^{-1}\). The standard rank-one
spiked-Wishart outlier law \citep{paul2007eigenstructure,benaych2011eigenvalues}
gives, in the supercritical regime, \(\ell\to(1+\kappa)(1+y/\kappa)\)
and \((\widehat v^\top v)^2\to o^2\), for fixed positive \(y\), including
\(y>1\). The upper root of
\(\kappa^2-(\ell-1-y)\kappa+y=0\) is continuous
at this outlier, hence \(\widehat\kappa_{\rm out}\to\kappa\) and
\(H=I-\eta\widehat v\widehat v^\top+o_p(1)\) in operator norm.

The unlabeled law is rotationally invariant around \(v\), so the component
of \(\widehat v\) in \(v^\perp\) has inner product \(o_p(1)\) with the
fixed direction \(w\). Consequently,
\[
 (\widehat v^\top b)^2\to p,\qquad
 (\widehat v^\top b)(\widehat v^\top\Sigma b)
   \to(1+\kappa)p,\qquad
 \widehat v^\top\Sigma\widehat v\to1+\kappa o^2.
\]
Direct expansion now yields
\(b^\top H b\to C\) and \(b^\top H\Sigma H b\to T\).

Conditional on the unlabeled split, write the aggregated moment as
\(\widehat m=A_d(b+\Sigma^{1/2}q)\), with \(A_d\) defined in the proof of
Theorem~\ref{thm:limit}. That proof shows \(A_d\to A_\infty\ne0\) and
that the whitened score error has bulk covariance
\(\Gamma_k I\), apart from a bounded-rank component. For the plain mean,
Lemma~\ref{lem:qforms} with \(M=\Sigma^{1/2}H\Sigma^{1/2}\) and
\(M=\Sigma^{1/2}H\Sigma H\Sigma^{1/2}\) gives
\[
 q^\top\Sigma^{1/2}H\Sigma^{1/2}q\to\Gamma_k/c_0,
 \qquad
 q^\top\Sigma^{1/2}H\Sigma H\Sigma^{1/2}q\to\Gamma_k/c_0.
\]
Indeed, both matrices have bounded operator norm and normalized trace
tending to one: they differ from the identity by uniformly bounded-rank
matrices. Their cross terms with the fixed conditional signal vectors
vanish. For each of the \(B\) blocks the same argument replaces
\(\Gamma_k/c_0\) by \(Q_B=B\Gamma_k/c_0\).

Since \(H\widehat S H=H\), the preceding limits show
\[
 \frac{z^\top\widehat S z}{A_d^2}\to C+Q_B,\qquad
 \frac{z^\top\Sigma z}{A_d^2}\to T+Q_B,\qquad
 \frac{z^\top b}{A_d}\to C,
 \quad z=H\widehat m.
\]
Thus the normalized predictor has limiting target covariance
\(C/\sqrt{C+Q_B}\) and limiting true index variance
\((T+Q_B)/(C+Q_B)\). The sign of \(A_d\) is handled exactly as in
Theorem~\ref{thm:limit}. Lemma~\ref{lem:hermite-identities} gives
\eqref{eq:structured-risk}. Each fixed block has the same risk limit,
so a data-dependent medoid selection has it too. Finally
\(\widehat S\succeq I\) for every sample; its inverse exists even when
the sample covariance is singular.
\end{proof}

\begin{proof}[Proof of Corollary~\ref{cor:price}]
The map \(c\mapsto[(1-y)(1+\Gamma_k/c)]^{-k/2}\) is strictly increasing, so
\(R_\infty\) is strictly decreasing in \(c\). The identity
\(R_\infty(c/B,c_u)=\epsilon\Leftrightarrow c/B=c_1^\star(\epsilon)\) gives
\(c_B^\star=Bc_1^\star\). For the expansion, every term of \(\Psi_k(r)\) with
\(i\geq1\) carries the factor \((r^2-1)^2\). Hence
\(\Psi_k(1/(1-y))=1+2ky+O(y^2)\). Also
\([(1-y)(1+x)]^{-k/2}=1+\tfrac k2(y-x)+O((x+y)^2)\) with
\(x=B\Gamma_k/c\). Substitution gives \(k(x+y)+O((x+y)^2)\).
\end{proof}

\section{Proof of the minimax lower bound}\label{app:minimax}

Let \(D'=d-2\geq32\). Fix a unit \(e_0\in v^\perp\) and orthonormal
\(e_1,\ldots,e_{D'}\in v^\perp\cap e_0^\perp\). For
\(b\in\{-1,1\}^{D'}\) and \(s\in(0,1)\), put
\[
 w_b=\sqrt{1-s^2}\,e_0+\frac{s}{\sqrt{D'}}\sum_{i=1}^{D'}b_ie_i
 \in\Sph^{D-1}.
\]
Then \(\ip{w_b}{w_{b'}}=1-2s^2H(b,b')/D'\), where \(H\) is the Hamming
distance. By~\eqref{eq:gram},
\(\norm{f_{w_b}-f_{w_{b'}}}^2=2\{1-(1-x)^k\}\) with
\(x=2(1-\lambda)s^2H/D'\in[0,2s^2]\).

Bernoulli's inequality gives \(1-(1-x)^k\leq kx\). For
\(x\leq1/(k-1)\), the Bonferroni bound
\((1-x)^k\leq1-kx+\binom k2x^2\) gives \(1-(1-x)^k\geq kx/2\). Choose
\(s^2=16\epsilon/(k(1-\lambda))\). The assumption
\(\epsilon\leq(1-\lambda)/32\) gives \(s^2\leq1/(2k)\), hence
\(x\leq1/(k-1)\). Thus
\[
 \frac{2k(1-\lambda)s^2H}{D'}\leq\norm{f_{w_b}-f_{w_{b'}}}^2
 \leq4k(1-\lambda)s^2 .
\]
By the Varshamov--Gilbert bound \citep[Lemma 2.9]{tsybakov2009}, there is
\(\Omega\subset\{-1,1\}^{D'}\) with \(|\Omega|\geq2^{D'/8}\) and pairwise
Hamming distance at least \(D'/8\). On \(\Omega\), every pairwise squared
\(L^2\) separation is at least \(k(1-\lambda)s^2/4=4\epsilon\).

Under Gaussian noise, the labeled sample of size \(n\) under \(w_b\) has
Kullback--Leibler divergence
\(n\norm{f_{w_b}-f_{w_{b'}}}^2/(2\sigma^2)\leq32n\epsilon/\sigma^2\) from
that under \(w_{b'}\), because the covariate laws coincide. Unlabeled
samples, the known parameters, and independent randomness have laws that
do not depend on \(b\). Let \(b\) be uniform on \(\Omega\). Then the mutual
information between \(b\) and all observations is at most
\(\max_{b,b'}\mathrm{KL}\leq32n\epsilon/\sigma^2\). Let \(\widehat b\)
minimize \(\norm{\widehat f-f_{w_{b'}}}\) over \(b'\in\Omega\). Fano's
inequality \citep[Chapter 2]{tsybakov2009} gives
\[
 \max_{b\in\Omega}\Prob_b\{\widehat b\neq b\}
 \geq1-\frac{32n\epsilon/\sigma^2+\log2}{(D'/8)\log2}
 \geq1-\frac14-\frac8{D'}\geq\frac12
\]
when \(n\leq\sigma^2D'\log2/(1024\epsilon)\) and \(D'\geq32\). If
\(\norm{\widehat f-f_{w_b}}<\sqrt\epsilon\), the triangle inequality and the
separation \(2\sqrt\epsilon\) force \(\widehat b=b\). Hence
\(\{\widehat b\neq b\}\subset\{\risk_{w_b}(\widehat f)\geq\epsilon\}\),
proving the probability statement. The expectation bound follows because
the risk is nonnegative:
\(\E\risk\geq\epsilon\Prob\{\risk\geq\epsilon\}\geq\epsilon/2\).

\section{Proofs for general unknown links and one-step ReLU gradients}\label{app:extensions}

\begin{proof}[Proof of Theorem~\ref{thm:general-link}]
By orthogonality of distinct Hermite polynomials under jointly Gaussian
inputs, \(\E[h_m(U)h_{m'}(V)]={\bf1}_{m=m'}(\mathrm{Cov}(U,V))^m\), so the
Gram kernel of \(f_w(X)=g(a_w^\top X)\) is
\[
 K_g(w,w')=\ip{f_w}{f_{w'}}_{L^2(P_X)}
 =\sum_{m=0}^\infty c_m^2[\lambda+(1-\lambda)\ip{w}{w'}]^m
 =\sum_{m=0}^\infty c_m^2 F_m(\ip{w}{w'}),
\]
where \(|F_m(t)|\leq1\) on \([-1,1]\) and \(\sum_{m\geq0}c_m^2=\norm{g}_{L^2}^2<\infty\),
so the series converges uniformly on \([-1,1]\). Define
\(A_g:L^2(\omega_D)\to L^2(P_X)\) by
\(A_g\psi=\int f_w\psi(w)\,d\omega_D(w)\). Since
\(\int\norm{f_w}_{L^2(P_X)}^2d\omega_D(w)=\norm{g}_{L^2}^2<\infty\),
\(A_g\) is Hilbert--Schmidt, and \(T_g=A_gA_g^*\) and \(K_g=A_g^*A_g\) are
compact positive self-adjoint operators with the same nonzero eigenvalues and multiplicities.

By uniform convergence of \(K_g\) and the Funk--Hecke calculation of
Appendix~\ref{app:spectrum} applied term by term to each \(F_m\), for every
degree-\(j\) spherical harmonic \(Y_{j,r}\),
\begin{align*}
 (K_g Y_{j,r})(w)
 &=\sum_{m=0}^\infty c_m^2\int_{-1}^1 F_m(t)Q_j(t)p_D(t)\,dt\,Y_{j,r}(w) \\
 &=\Big(\sum_{m=j}^\infty c_m^2\eta_{m,j}\Big)Y_{j,r}(w)
 =\eta_j(g)Y_{j,r}(w),
\end{align*}
using \(\eta_{m,j}=0\) for \(m<j\) and \(\eta_{0,0}=1\). Summing over \(j\)
gives
\[
 \sum_{j=0}^\infty N_{D,j}\eta_j(g)
 =\sum_{m=0}^\infty c_m^2\sum_{j=0}^m N_{D,j}\eta_{m,j}
 =\sum_{m=0}^\infty c_m^2=\norm{g}_{L^2}^2.
\]
The trace projection argument of Appendix~\ref{app:spectrum} then gives
\(\E\risk_W(\widehat f)\geq L_M(g)\). Since the approximation error
\(A(W,S)=\norm{f_W-P_Sf_W}^2\in[0,\norm{g}_{L^2}^2]\) satisfies
\(\E A\leq\epsilon+(\norm{g}_{L^2}^2-\epsilon)\Prob(A>\epsilon)\), the
failure-probability bound in~\eqref{eq:general-rank-bound} follows.
Finally, retaining only the degree-\(k\) harmonic eigenspace gives
\(L_M(g)\geq\eta_k(g)(N_{D,k}-M)_+\geq c_k^2\eta_{k,k}(N_{D,k}-M)_+\);
for \(M\leq N_{D,k}/2\) and \(D\geq k(k-1)\), \eqref{eq:top-weight} gives
\(L_M(g)\geq\tfrac14 c_k^2(1-\lambda)^k\).
\end{proof}

\begin{proof}[Proof of Proposition~\ref{prop:unknown-link}]
\emph{Part 1.} Fix any deterministic unit \(h\) and integer \(m\geq k\).
By multivariate Stein's lemma \citep{stein1981estimation} applied to the
polynomial \(F_m(x)=h_m(a_w^\top x)(h^\top x)^{k-1}\),
\begin{align*}
 \E[h_m(a_w^\top X)(h^\top X)^{k-1}X]
 &=\Sigma\Big(\sqrt m\,\E[h_{m-1}(a_w^\top X)(h^\top X)^{k-1}]a_w \\
 &\qquad +(k-1)\E[h_m(a_w^\top X)(h^\top X)^{k-2}]h\Big).
\end{align*}
Write \(U=a_w^\top X\sim N(0,1)\) and \(V=h^\top X/\tau_h\sim N(0,1)\),
where \(\tau_h^2=h^\top\Sigma h\). Any polynomial of degree \(r\) in \(V\)
lies in \(\spanof\{h_0(V),\ldots,h_r(V)\}\), which is orthogonal to
\(h_\ell(U)\) whenever \(\ell>r\).
For \(m>k\), we have \(m-1\geq k>k-1\) and \(m>k-2\), so both expectations
vanish identically. For \(m=k\), \(m>k-2\) annihilates the second term,
while the first term gives \(\sqrt k\cdot\sqrt{(k-1)!}(h^\top\Sigma a_w)^{k-1}\Sigma a_w
 =\sqrt{k!}(h^\top\Sigma a_w)^{k-1}\Sigma a_w\) (matching Lemma~\ref{lem:moment}).
For general \(g=\sum_{m=k}^\infty c_m h_m\in L^2(\mathcal N(0,1))\), the
partial sums \(g_N=\sum_{m=k}^N c_m h_m\) converge to \(g\) in
\(L^2(\mathcal N(0,1))\). Since \((h^\top X)^{k-1}X\in L^2(P_X)\),
Cauchy--Schwarz permits passing to the limit \(N\to\infty\), giving
\eqref{eq:general-moment}; the independent zero-mean noise vanishes.

\emph{Part 2.} Condition on \(\widehat a\) and write
\(\widehat u=\Sigma^{1/2}\widehat a\), \(a=\Sigma^{1/2}a_w\), and
\(\tilde c_m=s^m c_m\), so that
\(g(a^\top G)=\sum_{m=0}^\infty\tilde c_m h_m((sa)^\top G)\) and
\(\norm{\widehat u-sa}\leq\delta_a\), \(\norm{\widehat u}\leq2\).
Decompose \(\widehat f(X)-g(a_w^\top X)\) in whitened coordinates as
\[
 \sum_{m=0}^L(\widehat c_m-\tilde c_m)h_m(\widehat u^\top G)
 +\sum_{m=0}^L\tilde c_m\big(h_m(\widehat u^\top G)-h_m((sa)^\top G)\big)
 -\sum_{m>L}\tilde c_m h_m((sa)^\top G).
\]
Applying \((x+y+z)^2\leq3(x^2+y^2+z^2)\) in \(L^2(P_G)\):
\begin{itemize}
\item The third term has squared \(L^2\) norm
\(\sum_{m>L}c_m^2\leq\epsilon_{\rm tail}\).
\item By Lemma~\ref{lem:prediction}, the second term has \(L^2\) norm at
most \(\delta_a\sum_{m=0}^L|c_m|L_m\).
\item For the first term, \(\norm{h_m(\widehat u^\top G)}_{L^2}
 \leq\norm{h_m(\widehat u^\top G)}_{L^4}\leq H_m\)
 (from the proof of Lemma~\ref{lem:prediction}), so its \(L^2\) norm is at
 most \(\sum_{m=0}^L|\widehat c_m-\tilde c_m|H_m\).
\end{itemize}
Split \(\widehat c_m-\tilde c_m=(\widehat c_m-\bar c_m)+(\bar c_m-\tilde c_m)\),
where \(\bar c_m=\E[\widehat c_m\mid\widehat a]=\E[g(a^\top G)h_m(\widehat u^\top G)]\).
Because \(\tilde c_m=\E[g(a^\top G)h_m((sa)^\top G)]\), Cauchy--Schwarz and
Lemma~\ref{lem:prediction} bound the bias by
\[
 |\bar c_m-\tilde c_m|
 \leq\norm{g}_{L^2}\norm{h_m(\widehat u^\top G)-h_m((sa)^\top G)}_{L^2}
 \leq\norm{g}_{L^2}L_m\delta_a .
\]
For the variance on the independent split of size \(n_2\), Hölder's
inequality and \(\norm{h_m(\widehat u^\top G)}_{L^4}\leq H_m\) yield
\[
 \E[(\widehat c_m-\bar c_m)^2\mid\widehat a]
 \leq\frac1{n_2}\E\big[(g(a^\top G)^2+\sigma^2)h_m(\widehat u^\top G)^2\big]
 \leq\frac{(\norm{g}_{L^4}^2+\sigma^2)H_m^2}{n_2}
 \leq\frac{(M_6^{2/3}+\sigma^2)H_m^2}{n_2}.
\]
Applying the triangle inequality in \(L^2\) across \(m=0,\ldots,L\) and
combining the bias and variance terms gives~\eqref{eq:unknown-link-risk}.
Because the score variance of \(g(a_w^\top X)(h^\top X)^{k-1}X\) in
Lemma~\ref{lem:moment} replaces \((\E h_k(G)^6)^{1/3}\) by \(M_6^{1/3}\),
Stage~1 achieves \(\delta_a^2=O(\epsilon)\) in
\(n_1=O_{k,L,\kappa,\rho,\sigma,c_k,M_6}(d/\epsilon)\) labels while Stage~2
needs only \(n_2=O_{L,\sigma,M_6}(1/\epsilon)\) labels.
\end{proof}

\begin{proof}[Proof of Proposition~\ref{prop:one-step-relu}]
\emph{Part 1.} Condition on \(\mathcal F_u\). Let \(U=a_w^\top X\sim N(0,1)\)
and \(V=(w_0/\tau_0)^\top X\sim N(0,1)\), so \(\mathrm{Cov}(U,V)=q_0\) and
\(\mathbf 1\{w_0^\top X+b>0\}=\mathbf 1\{V>z_0\}\) with \(z_0=-b/\tau_0\).
For any smooth mollifier \(\phi_\delta\) converging to \(\phi_b(z)=\max(0,z+b)\)
with \(\phi'_\delta\to\mathbf 1\{\cdot+b>0\}\) and
\(\phi''_\delta\to\delta_{-b}\), Stein's lemma \citep{stein1981estimation}
gives
\[
 \E[h_k(a_w^\top X)\phi'_\delta(w_0^\top X)X]
 =\Sigma\big(\E[\sqrt k\,h_{k-1}(U)\phi'_\delta(\tau_0 V)]a_w
 +\E[h_k(U)\phi''_\delta(\tau_0 V)]w_0\big).
\]
Passing to the limit \(\delta\downarrow0\):
\begin{itemize}
\item For the coefficient of \(a_w\), write
\(U=q_0 V+\sqrt{1-q_0^2}\,W_\perp\) with \(W_\perp\sim N(0,1)\) independent
of \(V\). Since \(\E[h_{k-1}(U)\mid V]=q_0^{k-1}h_{k-1}(V)\) and
\(h_{k-1}(v)\varphi(v)=-(k-1)^{-1/2}(h_{k-2}\varphi)'(v)\) for \(k\geq2\)
(Rodrigues's identity),
\[
 A_\phi(b)=\sqrt k\,q_0^{k-1}\int_{z_0}^\infty h_{k-1}(v)\varphi(v)\,dv
 =\sqrt{\frac{k}{k-1}}\,\varphi(z_0)h_{k-2}(z_0)\,q_0^{k-1}.
\]
\item For the coefficient of \(w_0\), changing variables \(t=\tau_0 v+b\)
gives
\[
 B_\phi(b)=\frac1{\tau_0}\E[h_k(U)\mid V=z_0]\varphi(z_0)
 =\frac{\varphi(z_0)}{\tau_0}\,h_k(z_0)\,q_0^k .
\]
\end{itemize}
Independent zero-mean noise \(\xi\) contributes zero, proving~\eqref{eq:relu-stein}.
Evaluating \(h_0(0)=1\) and \(h_1(z_0)=z_0=-b/\tau_0\) gives the displayed
special cases for \(k=2\) and \(k=3\).

\emph{Part 2.} In population, write \(w_1^\star=\Sigma^{-1}\E[\widehat g_\phi(b)\mid\mathcal F_u]
 =A_\phi(b)a_w+B_\phi(b)w_0\). Its \(\Sigma\)-orthogonal projection against
\(w_0\) is
\[
 z_\perp^\star
 =w_1^\star-\frac{w_0^\top\Sigma w_1^\star}{w_0^\top\Sigma w_0}w_0
 =A_\phi(b)\Big(a_w-\frac{w_0^\top\Sigma a_w}{w_0^\top\Sigma w_0}w_0\Big),
\]
so \(B_\phi(b)w_0\) cancels identically and
\(a_w\in\spanof\{w_0,z_\perp^\star\}\) whenever \(A_\phi(b)\neq0\).
In population whitened coordinates, let \(u_0=\Sigma^{1/2}w_0/\tau_0\) and
\(a=\Sigma^{1/2}a_w\) (both unit vectors). Then
\(\Sigma^{1/2}z_\perp^\star=A_\phi(b)(a-q_0 u_0)\) has squared norm
\(A_\phi(b)^2(1-q_0^2)\). Since \(1-q_0^2\geq\frac12(1-\lambda)>0\) on the
unlabeled PCA event of Lemma~\ref{lem:pca} (with \(e\leq\min\{\kappa\rho/8,1/8\}\),
and \(q_0\to\sqrt\lambda<1\)), \(\norm{\Sigma^{1/2}z_\perp^\star}\) is
bounded strictly away from zero.

For the empirical variance of \(Z_i^{\rm ReLU}=Y_i\mathbf 1\{w_0^\top X_i+b>0\}X_i\),
boundedness of the indicator gives
\begin{align*}
 \E[\norm{Z_i^{\rm ReLU}}^2\mid\mathcal F_u]
 &\leq\E[Y_i^2\norm{X_i}^2]
 \leq(1+\kappa)\big(\E[h_k(U)^2\norm{G}^2]+\sigma^2 d\big) \\
 &\leq(1+\kappa)d\big(\sqrt3\norm{h_k}_{L^4}^2+\sigma^2\big),
\end{align*}
by Cauchy--Schwarz on each coordinate (\(\E G_j^4=3\)). Hence
\(\norm{\widehat g_\phi(b)-\E[\widehat g_\phi(b)\mid\mathcal F_u]}_2
 =O_p(\sqrt{(1+\kappa)d/n_1})\). Together with
\(\norm{\widehat\Sigma-\Sigma}_{\op}\leq e=O(\sqrt{d/n_u})\), this gives
\[
 \norm{\Sigma^{1/2}(z_\perp-z_\perp^\star)}_2=O_p(e+\sqrt{d/n_1}).
\]
Letting \(P\) be the orthogonal projector onto
\(\spanof\{\Sigma^{1/2}w_0,\Sigma^{1/2}\widehat w_\perp\}\), the distance
from \(a\) to this subspace obeys
\[
 \norm{(I-P)a}_2
 \leq\frac{\norm{\Sigma^{1/2}(z_\perp-z_\perp^\star)}_2}
          {\norm{\Sigma^{1/2}z_\perp^\star}_2}
 =O_p(e+\sqrt{d/n_1}),
\]
so squared whitened projection error is at most
\(\epsilon\) once \(n_u,n_1=O_{k,\kappa,\rho,\sigma,b}(d/\epsilon)\).
\end{proof}

\section{Numerical summaries}\label{app:numerics}

Tables~\ref{tab:constants}--\ref{tab:runtime} are generated by
\path{paper/make_revision_tables.py} from the exact analytical formulas and
the experimental summary at \(\kappa=2\), \(\rho=0.4\), \(\sigma=0.5\),
\(\gamma=0.05\), and \(\epsilon=0.1\); the runtime table is measured on CPU.

\begin{table}[H]
\centering
\scriptsize
\setlength{\tabcolsep}{3.5pt}
\begin{tabular}{ccccccccc}
\toprule
\(k\) & \(V_k\) & \(L_k\) & \(V/(dA_{\min}^2)\) & \(\Gamma_k\) & \(n\) suff.\ (medoid) & \(n\) suff.\ (mean) & \(n\) limit (medoid) & \(n\) limit (mean)\\
\midrule
2 & 58.4 & 4.90 & 8210 & 3.7 & \(1.15\times10^{15}\) & \(1.03\times10^{13}\) & \(1.13\times10^{6}\) & \(4.79\times10^{4}\) \\
3 & 2048.9 & 22.25 & 7203310 & 27.2 & \(2.09\times10^{19}\) & \(1.87\times10^{17}\) & \(1.24\times10^{7}\) & \(4.18\times10^{5}\) \\
\bottomrule
\end{tabular}
\caption{Constants of Theorem~\ref{thm:upper} and
Proposition~\ref{prop:mean}, sufficient label budgets at \(d=512\), and
the exact limiting label thresholds of Corollary~\ref{cor:price} at
\(n_u=n\). Here \(\Gamma_k\) is evaluated at \(y=0\).}
\label{tab:constants}
\end{table}

\begin{table}[H]
\centering
\scriptsize
\begin{tabular}{cccccc}
\toprule
\(k\) & aggregation & normalization & Lipschitz & score variance\(/d\) & amplitude\(^{-2}\)\\
\midrule
2 & \(4.5\times10^{3}\) / \(3.1\times10^{1}\) & \(2.6\times10^{2}\) / 1.0 & \(2.4\times10^{1}\) / 2.0 & \(6.6\times10^{2}\) / 8.1 & \(1.2\times10^{1}\) / \(4.6\times10^{-1}\) \\
3 & \(4.5\times10^{3}\) / \(3.1\times10^{1}\) & \(2.6\times10^{2}\) / 1.0 & \(5.0\times10^{2}\) / 3.0 & \(6.9\times10^{4}\) / \(1.9\times10^{2}\) & \(1.0\times10^{2}\) / \(1.4\times10^{-1}\) \\
\bottomrule
\end{tabular}
\caption{Factorization of the sufficient medoid budget
\(n=(144B)(256)(L_k^2)(V/d)(A_{\min}^{-2})\,d/\epsilon\) against the
first-order sharp budget
\(n\approx(B)(1)(k)(\Gamma_kA_\infty^2)(A_\infty^{-2})\,d/\epsilon\) from
Corollary~\ref{cor:price}. Each cell reads ``bound / sharp''.}
\label{tab:ledger}
\end{table}

\begin{table}[H]
\centering
\scriptsize
\begin{tabular}{ccccccc}
\toprule
\(k\) & \(d\) & \(\epsilon_0\) & \(\gamma_0\) & \(M_{\min}(\epsilon_0,\gamma_0)\) & \(\lfloor N_{d-1,k}/2\rfloor\) & \(M_{\min}(0.1,0.1)\)\\
\midrule
2 & 16 & 0.0506 & 0.0253 & 112 & 59 & 76 \\
2 & 64 & 0.0506 & 0.0253 & 1,702 & 1,007 & 1,119 \\
2 & 256 & 0.0506 & 0.0253 & 26,855 & 16,319 & 17,522 \\
2 & 512 & 0.0506 & 0.0253 & 107,166 & 65,407 & 69,831 \\
3 & 16 & 0.0322 & 0.0161 & 651 & 332 & 205 \\
3 & 64 & 0.0322 & 0.0161 & 37,215 & 21,808 & 11,982 \\
3 & 256 & 0.0322 & 0.0161 & 2,304,072 & 1,397,952 & 743,064 \\
3 & 512 & 0.0322 & 0.0161 & 18,326,789 & 11,184,512 & 5,910,910 \\
\bottomrule
\end{tabular}
\caption{Necessary representation ranks under the criterion of
Theorem~\ref{thm:separation} and under the empirical criterion of
Section~\ref{sec:experiments}. The theorem's lower bound uses the
sufficient rank condition \(M\leq\lfloor N_{d-1,k}/2\rfloor\).}
\label{tab:criteria}
\end{table}

\begin{table}[H]
\centering
\scriptsize
\begin{tabular}{cccccccc}
\toprule
\(k\) & \(d\) & \(M_{\min}\) & \(n^\star/M_{\min}\) & bootstrap 95\% & largest grid \(n<M_{\min}\) & failures & CP upper\\
\midrule
2 & 256 & 17,522 & 1.745 & [1.745, 1.745] & 16,384 & 64/64 & 1.000 \\
2 & 512 & 69,831 & 0.876 & [0.876, 0.876] & 65,536 & 0/64 & 0.046 \\
3 & 256 & 743,064 & 0.336 & [0.329, 0.347] & 524,288 & 0/64 & 0.046 \\
3 & 512 & 5,910,910 & 0.084 & [0.083, 0.085] & 4,194,304 & 0/64 & 0.046 \\
\bottomrule
\end{tabular}
\caption{Plain-mean thresholds relative to \(M_{\min}\). Bootstrap
intervals use 500 joint-bootstrap replicates. ``Failures'' counts trials with
risk above \(0.1\) at the largest grid point below \(M_{\min}\); CP is the
one-sided 95\% Clopper--Pearson upper bound for the failure probability
there.}
\label{tab:crossover}
\end{table}

\begin{table}[H]
\centering
\scriptsize
\begin{tabular}{ccccccc}
\toprule
\(k\) & aggregation & \(d\) & points & measured/limit median risk & limit \(n\) at \(\epsilon=0.1\) & measured median \(n\)\\
\midrule
2 & mean & 64 & 5 & [0.954, 1.024] & \(5.98\times10^{3}\) & \(6.33\times10^{3}\) \\
2 & mean & 512 & 5 & [0.990, 1.002] & \(4.79\times10^{4}\) & \(5.05\times10^{4}\) \\
2 & medoid & 64 & 7 & [0.699, 0.770] & \(1.42\times10^{5}\) & \(1.06\times10^{5}\) \\
2 & medoid & 512 & 6 & [0.889, 0.901] & \(1.13\times10^{6}\) & \(1.02\times10^{6}\) \\
3 & mean & 64 & 7 & [0.962, 1.035] & \(5.22\times10^{4}\) & \(5.41\times10^{4}\) \\
3 & mean & 512 & 7 & [1.001, 1.018] & \(4.18\times10^{5}\) & \(4.42\times10^{5}\) \\
3 & medoid & 64 & 4 & [0.698, 0.733] & \(1.55\times10^{6}\) & \(1.10\times10^{6}\) \\
3 & medoid & 512 & 4 & [0.869, 0.891] & \(1.24\times10^{7}\) & \(1.14\times10^{7}\) \\
\bottomrule
\end{tabular}
\caption{Measured median risk divided by \(R_\infty\) over all grid points
with median risk in \([0.005,0.3]\), and limiting versus measured
median-risk thresholds at \(\epsilon=0.1\).}
\label{tab:asymptotic}
\end{table}

\begin{table}[H]
\centering
\scriptsize
\begin{tabular}{ccccccc}
\toprule
\(n=n_u\) & medoid (s) & medoid (MiB) & mean (s) & mean (MiB) & NTK-KRR+LOO (s) & NTK-KRR (MiB)\\
\midrule
2,048 & 0.002 & 1.0 & 0.001 & 0.6 & 1.58 & 225 \\
8,192 & 0.004 & 2.5 & 0.002 & 2.1 & 45.77 & 3586 \\
\bottomrule
\end{tabular}
\caption{CPU wall-clock time and peak traced memory at \(k=2\), \(d=32\);
NTK-KRR includes kernel construction, one eigendecomposition, and exact
LOO over 19 penalties.}
\label{tab:runtime}
\end{table}


\begin{thebibliography}{22}
\providecommand{\natexlab}[1]{#1}
\providecommand{\url}[1]{\texttt{#1}}
\expandafter\ifx\csname urlstyle\endcsname\relax
  \providecommand{\doi}[1]{doi: #1}\else
  \providecommand{\doi}{doi: \begingroup \urlstyle{rm}\Url}\fi

\bibitem[Abbe et~al.(2023)Abbe, Boix-Adser{\`a}, and Misiakiewicz]{abbe2023sgd}
Emmanuel Abbe, Enric Boix-Adser{\`a}, and Theodor Misiakiewicz.
\newblock {SGD} learning on neural networks: Leap complexity and
  saddle-to-saddle dynamics.
\newblock In \emph{Proceedings of the 36th Conference on Learning Theory
  (COLT)}, 2023.
\newblock URL \url{https://arxiv.org/abs/2302.11055}.

\bibitem[Atkinson and Han(2012)]{atkinson2012spherical}
Kendall Atkinson and Weimin Han.
\newblock \emph{Spherical Harmonics and Approximations on the Unit Sphere: An
  Introduction}.
\newblock Springer Berlin Heidelberg, 2012.
\newblock \doi{10.1007/978-3-642-25983-8}.
\newblock URL \url{https://doi.org/10.1007/978-3-642-25983-8}.

\bibitem[Ba et~al.(2022)Ba, Erdogdu, Suzuki, Wang, Wu, and Yang]{ba2022high}
Jimmy Ba, Murat~A. Erdogdu, Taiji Suzuki, Zhichao Wang, Denny Wu, and Greg
  Yang.
\newblock High-dimensional asymptotics of feature learning: How one gradient
  step improves the representation.
\newblock In \emph{Advances in Neural Information Processing Systems},
  volume~35, 2022.
\newblock URL \url{https://arxiv.org/abs/2205.01445}.

\bibitem[Bai and Silverstein(2010)]{bai2010spectral}
Zhidong Bai and Jack~W. Silverstein.
\newblock \emph{Spectral Analysis of Large Dimensional Random Matrices}.
\newblock Springer, second edition, 2010.

\bibitem[Ben~Arous et~al.(2021)Ben~Arous, Gheissari, and
  Jagannath]{benarous2021online}
G{\'e}rard Ben~Arous, Reza Gheissari, and Aukosh Jagannath.
\newblock Online stochastic gradient descent on non-convex losses from
  high-dimensional inference.
\newblock \emph{Journal of Machine Learning Research}, 22\penalty0
  (106):\penalty0 1--51, 2021.

\bibitem[Benaych-Georges and Nadakuditi(2011)]{benaych2011eigenvalues}
Florent Benaych-Georges and Raj~Rao Nadakuditi.
\newblock The eigenvalues and eigenvectors of finite, low rank perturbations of
  large random matrices.
\newblock \emph{Advances in Mathematics}, 227\penalty0 (1):\penalty0 494--521,
  2011.

\bibitem[Bietti et~al.(2022)Bietti, Bruna, Sanford, and
  Song]{bietti2022learning}
Alberto Bietti, Joan Bruna, Clayton Sanford, and Min~Jae Song.
\newblock Learning single-index models with shallow neural networks.
\newblock In \emph{Advances in Neural Information Processing Systems},
  volume~35, 2022.
\newblock URL \url{https://arxiv.org/abs/2210.11444}.

\bibitem[Cho and Saul(2009)]{cho2009kernel}
Youngmin Cho and Lawrence~K. Saul.
\newblock Kernel methods for deep learning.
\newblock In \emph{Advances in Neural Information Processing Systems},
  volume~22, 2009.
\newblock URL
  \url{https://papers.nips.cc/paper/3628-kernel-methods-for-deep-learning}.

\bibitem[Damian et~al.(2022)Damian, Lee, and Soltanolkotabi]{damian2022neural}
Alex Damian, Jason~D. Lee, and Mahdi Soltanolkotabi.
\newblock Neural networks can learn representations with gradient descent.
\newblock In \emph{Proceedings of the 35th Conference on Learning Theory
  (COLT)}, 2022.
\newblock URL \url{https://arxiv.org/abs/2206.15144}.

\bibitem[Damian et~al.(2023)Damian, Nichani, Ge, and Lee]{damian2023smoothing}
Alex Damian, Eshaan Nichani, Rong Ge, and Jason~D. Lee.
\newblock Smoothing the landscape boosts the signal for {SGD}: Optimal sample
  complexity for learning single index models.
\newblock In \emph{Advances in Neural Information Processing Systems},
  volume~36, 2023.

\bibitem[Dudeja and Hsu(2018)]{dudeja2018learning}
Rishabh Dudeja and Daniel Hsu.
\newblock Learning single-index models in gaussian space.
\newblock In \emph{Proceedings of the 31st Conference on Learning Theory
  (COLT)}, 2018.

\bibitem[Ghorbani et~al.(2019)Ghorbani, Mei, Misiakiewicz, and
  Montanari]{ghorbani2019linearized}
Behrooz Ghorbani, Song Mei, Theodor Misiakiewicz, and Andrea Montanari.
\newblock Linearized two-layers neural networks in high dimension.
\newblock arXiv:1904.12191, 2019.
\newblock URL \url{https://arxiv.org/abs/1904.12191}.

\bibitem[Ghorbani et~al.(2020)Ghorbani, Mei, Misiakiewicz, and
  Montanari]{ghorbani2020when}
Behrooz Ghorbani, Song Mei, Theodor Misiakiewicz, and Andrea Montanari.
\newblock When do neural networks outperform kernel methods?
\newblock arXiv:2006.13409, 2020.
\newblock URL \url{https://arxiv.org/abs/2006.13409}.

\bibitem[Jacot et~al.(2018)Jacot, Gabriel, and Hongler]{jacot2018ntk}
Arthur Jacot, Franck Gabriel, and Cl{\'e}ment Hongler.
\newblock Neural tangent kernel: Convergence and generalization in neural
  networks.
\newblock In \emph{Advances in Neural Information Processing Systems},
  volume~31, 2018.
\newblock URL
  \url{https://papers.nips.cc/paper/8076-neural-tangent-kernel-convergence-and-generalization-in-neural-networks}.

\bibitem[Janson(1997)]{janson1997gaussian}
Svante Janson.
\newblock \emph{Gaussian Hilbert Spaces}, volume 129 of \emph{Cambridge Tracts
  in Mathematics}.
\newblock Cambridge University Press, 1997.

\bibitem[Mei et~al.(2021)Mei, Misiakiewicz, and
  Montanari]{mei2021generalization}
Song Mei, Theodor Misiakiewicz, and Andrea Montanari.
\newblock Generalization error of random features and kernel methods:
  hypercontractivity and kernel matrix concentration.
\newblock arXiv:2101.10588, 2021.
\newblock URL \url{https://arxiv.org/abs/2101.10588}.

\bibitem[Minsker(2015)]{minsker2015median}
Stanislav Minsker.
\newblock Geometric median and robust estimation in {Banach} spaces.
\newblock \emph{Bernoulli}, 21\penalty0 (4):\penalty0 2308--2335, 2015.
\newblock \doi{10.3150/14-BEJ645}.
\newblock URL \url{https://arxiv.org/abs/1308.1334}.

\bibitem[Mondelli and Montanari(2018)]{mondelli2018fundamental}
Marco Mondelli and Andrea Montanari.
\newblock Fundamental limits of weak recovery with applications to phase
  retrieval.
\newblock In \emph{Proceedings of the 31st Conference on Learning Theory
  (COLT)}, 2018.

\bibitem[Mousavi-Hosseini et~al.(2023)Mousavi-Hosseini, Wu, Suzuki, and
  Erdogdu]{mousavi2023structured}
Alireza Mousavi-Hosseini, Denny Wu, Taiji Suzuki, and Murat~A. Erdogdu.
\newblock Gradient-based feature learning under structured data.
\newblock arXiv:2309.03843, 2023.
\newblock URL \url{https://arxiv.org/abs/2309.03843}.

\bibitem[Paul(2007)]{paul2007eigenstructure}
Debashis Paul.
\newblock Asymptotics of sample eigenstructure for a large dimensional spiked
  covariance model.
\newblock \emph{Statistica Sinica}, 17\penalty0 (4):\penalty0 1617--1642, 2007.
\newblock URL
  \url{https://www3.stat.sinica.edu.tw/statistica/oldpdf/A17n418.pdf}.

\bibitem[Stein(1981)]{stein1981estimation}
Charles~M. Stein.
\newblock Estimation of the mean of a multivariate normal distribution.
\newblock \emph{The Annals of Statistics}, 9\penalty0 (6):\penalty0 1135--1151,
  1981.

\bibitem[Tsybakov(2009)]{tsybakov2009}
Alexandre~B. Tsybakov.
\newblock \emph{Introduction to Nonparametric Estimation}.
\newblock Springer, 2009.

\end{thebibliography}
\end{document}